%% file: main.tex
\documentclass[11pt]{article}
\usepackage[preprint]{acl}
\usepackage{microtype}
\usepackage[english]{babel}
\babelfont{rm}[Extension=.otf,UprightFont=*-regular,BoldFont=*-bold,ItalicFont=*-italic,BoldItalicFont=*-bolditalic]{texgyretermes}
\newfontfamily\notodisplay{NotoSansDisplay-Regular.ttf}[Path=fonts/]
\usepackage{booktabs}
\usepackage{tabularx}
\usepackage{array}
\usepackage{graphicx}
\usepackage{pgfplots}
\pgfplotsset{compat=1.17}

\makeatletter
\newcommand{\qtmdef}[2]{\expandafter\def\csname qtm@#1\endcsname{#2}}
\newcommand{\Q}[1]{\ifcsname qtm@#1\endcsname\csname qtm@#1\endcsname\else
  \textbf{\textcolor{red}{[#1?]}}\PackageWarning{qtm}{Undefined number #1}\fi}
\makeatother
\input{generated/numbers.tex}
\input{generated/case_data_c.tex}

\makeatletter\newcommand{\C}[1]{\@ifundefined{case@#1}{\textcolor{red}{[#1?]}\PackageWarning{qtm}{Undefined number #1}}{\csname case@#1\endcsname}}\makeatother


\graphicspath{{figures/}{figures/external/}}
\newcommand{\CTH}[1]{CTH~#1}
\newcommand{\term}[1]{\textit{#1}}
\defcitealias{chd}{CHD}\defcitealias{cad}{CAD}\defcitealias{cda}{CDA}
\defcitealias{tischler2001hhw}{HHW}\defcitealias{tischler1977heg}{HEG}

\title{Orphans and Archetypes: Quantitative Tradition Mapping\\ for Fragmentary Hittite Texts}

\author{Shai Gordin \\ Department of Land of Israel and Archaeology, Ariel University \\ Digital Humanities and Social Sciences Hub, The Open University of Israel \\ \texttt{shaigo@ariel.ac.il}}

\begin{document}
\maketitle

\begin{abstract}
Many Hittite clay tablets in cuneiform survive only as fragments with a few legible words, and
thousands of them cannot be assigned to a known group of texts. I treat this problem as text
classification with abstention: a fragment is assigned to one of \Q{trad.countword} ritual and
festival traditions, or the model abstains. The model, Quantitative Tradition Mapping (QTM),
compares tf-idf profiles of word forms and sign n-grams with each tradition's average profile (its
centroid). It counts only signs still visible on the tablet. It abstains when the lead of the best
tradition over the next is below a threshold, set so that \Q{E2.precision} of decisions on held-out
fragments of the same size are correct. Because the model is linear, each decision is an exact sum
of per-word contributions, which expert philologists can check. QTM classifies \Q{E1.both.acc} of
held-out manuscripts correctly and assigns \Q{E5.assigned} of \Q{corpus.orphans_used} unassigned
fragments. The traditions themselves form a tree, through which the model assigns
\Q{T.orph.group} more fragments to a group of traditions instead of abstaining. A linear SVM is
\Q{B.svm.gain} points more accurate, but its decisions are harder to check. Content words decide
(deities, officials, ritual objects), not scribal spelling habits. The same test applies to any scholarly grouping of a
fragmentary historical corpus.
\end{abstract}

%% ==========================================================================================
\input{figures/map_fragment_fig_cshum.tex}

\section{Introduction}
\label{sec:intro}

Figure~\ref{fig:fragment}b--d shows KBo 24.8, a fragment from Ḫattuša with \Q{fig1.words} legible
words. The catalogue of Hittite texts files it under \CTH{470}, a bin for ``fragments of rituals'',
meaning it is not assigned to any known composition. A Hittitologist would ask of it: which ritual
tradition does it belong to, and on what evidence? Its most telling words are the title of the Old
Woman, \textsuperscript{MUNUS}ŠU.GI, a ritual practitioner, still visible on the tablet. This paper
asks the same question, automatically, of every such fragment, and answers it with evidence a
philologist can check. For KBo 24.8 the answer is the \Q{fig1.assigned}, with the
\Q{fig1.runnerup} as the nearest alternative.

Hittite is the oldest attested Indo-European language, written in cuneiform in central Anatolia
(modern Turkey) from the 16th to the early 12th century BCE. Most texts come from the archives of
Ḫattuša (modern Boğazköy), with smaller archives at Šapinuwa, Šamuḫa, Tapikka and Šarišša
(Figure~\ref{fig:fragment}a; \citealp{klinger2022writing,vandenhout2020literacy}). Some 30,000
tablets and fragments survive, most of them small pieces. TLH\textsuperscript{dig}, the digital
edition of the Hethitologie-Portal Mainz, makes the corpus machine-readable \citep{tlhdig04}: its
release 0.4 holds \Q{tlh.texts} manuscripts with about \Q{tlh.words} million words. Besides Hittite,
the texts record Luwian, Palaic, Hattian, Hurrian, Akkadian and Sumerian, and words of an Indo-Aryan
language \citep{yakubovich2022peoples,vandenhout2020literacy}.\footnote{A ninth language, named after
the land of Kalašma, was published only recently \citep{rieken2024kalasma}.} Much of this variety is
found in rituals and festivals collected from Kizzuwatna in the southeast, from Arzawa in the west
and from northern Syria (Figure~\ref{fig:fragment}a). Each of these traditions kept its own gods,
specialists and ritual language.

A \term{composition} is one text known from several manuscripts (copies); Laroche's
\textit{Catalogue des textes hittites} (CTH) gives each a number \citep{laroche1971catalogue,cthportal}.
Fragments that could not be matched to a composition went into residual bins: \CTH{470}
``fragments of rituals'' (\Q{rel.470.texts} manuscripts in TLH\textsuperscript{dig}), \CTH{500}
``fragments of Kizzuwatna rituals'' (\Q{rel.500.texts}), \CTH{670} ``fragments of festivals''
(\Q{rel.670.texts}) and \CTH{832} ``fragments of various content'' (\Q{rel.832.texts}). I call a
fragment that no composition claims an \term{orphan}. I study the \CTH{470} fragments and the
\Q{orph.ebo_texts} small fragments that TLH\textsuperscript{dig} edits under the siglum EBo, and
classify the other bins as a test. Philologists place a fragment by finding a \term{parallel} (a
similar passage in another text), a \term{duplicate} (another copy of the same text) or a
\term{join} (another piece of the same tablet). Most orphans have no known parallel, so I start one
step earlier, at the tradition.

\paragraph{The task.}
In machine-learning terms this is text classification with abstention, also called selective
classification \citep{chow1970reject}: each fragment is assigned to one of \Q{trad.countword}
classes, the ritual and festival traditions that Hittitology defines, or the model abstains.
Humanities scholars call this attribution, as in stylometry and machine learning for ancient
languages \citep{stamatatos2009survey,sommerschield2023survey}. Three things make it hard. The
inputs are very short (half the orphans have \Q{corpus.orphan_median} or fewer legible words), and
classification grows less reliable the shorter the text \citep{eder2015size}. The inputs are
damaged, and the editors' restorations of broken signs could carry their expectations into the
input. And for a philologist a decision is useful only if the model can abstain and shows evidence that
can be checked. This paper turns the unsupervised mapping of \citet{gordin2025matters} into such a
classifier, Quantitative Tradition Mapping (QTM). Table~\ref{tab:glossary} gives the
philological terms the paper uses and their machine-learning counterparts. The contributions are:
\begin{enumerate}
  \item the first classifier that assigns Hittite fragments to traditions by their text: a nearest-centroid model over tf-idf word and
    sign n-grams that abstains below a margin calibrated on held-out fragments of the same length
    (Section~\ref{sec:method});
  \item exact explanations: the model is linear, so each decision is a sum of per-word
    contributions that a philologist can check, compared with logistic regression and a linear SVM
    (Sections~\ref{sec:validation}, \ref{sec:decision});
  \item an evaluation that tests the scholarly classes themselves: compositions held out whole,
    labels shuffled within script period, and clusters found without labels compared with
    traditions, genres, compositions, scribes and dates (Sections~\ref{sec:validation}--\ref{sec:recovery},
    \ref{sec:groupings});
  \item a classification of every manuscript of Laroche's residual bins, each with its deciding
    words and candidate duplicates and joins (Section~\ref{sec:orphans}, Appendix~\ref{sec:bins});
  \item a tree of the traditions, with branch support, down which a fragment too short for a
    tradition is still assigned to a group of traditions (Section~\ref{sec:tree}).
\end{enumerate}

\begin{table}[t]
  \centering
  \scriptsize
  \setlength{\tabcolsep}{3pt}
  \begin{tabular}{@{}>{\raggedright\arraybackslash}p{17mm} >{\raggedright\arraybackslash}p{33mm} >{\raggedright\arraybackslash}p{20mm}@{}}
    \toprule
    Term & Meaning here & ML counterpart \\
    \midrule
    manuscript & one tablet or fragment, usually broken & document \\
    composition & one text known from several manuscripts (copies), with a CTH number & group of near-duplicates \\
    tradition & texts sharing origin, practitioners, gods and ritual language & class (\Q{trad.count}) \\
    reference manuscripts & manuscripts of known tradition, $\geq$17 legible words & labelled training set \\
    orphan & fragment that no composition claims & unlabelled test item \\
    legible & visible on the tablet, not restored by the editors & input after masking \\
    margin & lead of the best tradition over the next & confidence score \\
    \bottomrule
  \end{tabular}
  \caption{Terms used in this paper.}
  \label{tab:glossary}
\end{table}

%% ==========================================================================================

\section{Related work}
\label{sec:related}

\paragraph{Machine learning for ancient texts.}
Attribution by place, date or author is a main task of machine learning for ancient languages
\citep{sommerschield2023survey,assael2022ithaca}. Work on cuneiform has addressed transliteration
\citep{gordin2020reading}, translation \citep{gutherz2023translating,yavasan2025clay}, language and
dialect identification \citep{jauhiainen2019cuneiform}, dating tablets by their shape
\citep{kapon2024shaping} and sorting sign forms by script style \citep{yugay2024stylistic}. \citet{simonjetz2024reconstruction} link cuneiform fragments in the eBL dataset to known Babylonian
compositions and to other fragments by shared sign sequences. For
Hittite, images have been used to assign stele fragments to their cities \citep{kayikci2026stele}
and to tell apart two scribal hands on one tablet \citep{kohmoto2025cnn}.
\citet{tyndall2012toward} trained a statistical classifier to assign Hittite fragments to their CTH
compositions. It worked better when the editors' restorations were included than with the
preserved signs alone. These studies
use a fixed set of classes and always decide; none assigns Hittite fragments to traditions, or
abstains.\looseness=-1

\paragraph{Stylometry and stemmatics.}
Stylometry attributes a text to its author by the frequencies of habits a writer does not control
\citep{burrows2002delta,juola2008authorship,stamatatos2009survey}; genre can mask these habits
\citep{kestemont2012crossgenre}, and open candidate sets call for rejecting texts that fit no class
\citep{scheirer2013openset,boriceanu2026style}. Hittite spelling varies with date, school and individual
\citep{gordin2015scribal,weeden2011logograms,vandenhout2009dating,waal2015diplomatics}. Stemmatics
traces the copies of one work, its \term{witnesses}, back to a lost \term{archetype} through shared
errors \citep{maas1958textual,barbrook1998phylogeny,roos2009stemmatology,trovato2014lachmann}. A
Hittite ritual tradition fits neither model: it is not one work with one tree of copies, Hittitology
has rarely aimed at an \textit{Urtext} \citep[39f.]{christiansen2011methoden}, variants could arise
from memorisation as well as copying \citep{marcuson2016memorization}, and many scribes copied and
re-edited the texts \citep{gordin2015scribal}.\looseness=-1

\paragraph{Ritual and festival traditions.}
Laroche's CTH sorted texts by genre first and by language second. Later scholarship defines a
ritual tradition by the origin of its practitioners, its cult and its ritual language, so one
tradition can be scattered over several CTH ranges. The ritual of the Kizzuwatnean Old Woman
Maštigga, for instance, is filed under the named practitioners at \CTH{404}, not with the
Kizzuwatna rituals at \CTH{471}--500 \citep{miller2004studies}, and the rituals of the AZU priest
(\CTH{701}) sit in the Hurrian block \citep{salvini1986chs}. The festivals have been regrouped by
cult geography \citep{gorke2022hurrian,trameri2024kizzuwatna} and, in the Hethitische Festrituale
project (HFR), into edition modules such as the Luwian and the Palaic festivals
\citep{hfr,gorke2020hatti}. \citet{gordin2025matters} clustered about 1,000 Hurrian and Luwian
festival manuscripts by the tf-idf weights of their words and compared the clusters with four
geographic and cultural spheres of earlier scholarship; I test these spheres as hypotheses
(Sections~\ref{sec:recovery}, \ref{sec:tree}).

%% ==========================================================================================
\section{Data}
\label{sec:data}

\paragraph{Corpus and annotation.}
I use TLH\textsuperscript{dig} 0.4 \citep{tlhdig04}, one row per word as in \citet{yavasan2025clay}. TLH\textsuperscript{dig} has three
layers. The \term{transliteration} is the editors' reading. It marks the state of each sign
(preserved, damaged, restored, lost), logograms and determinatives, and gives a normalised form of
each word \citep[8]{hfrannotation}. The \term{cuneiform} layer renders each line in Unicode,
without word division. The \term{analysis}, made by the HFR tool \citep{hfr}, gives each word a
lemma, a German dictionary gloss and a form. Most analyses are automatic; experts checked them in
most festival manuscripts (\Q{prev.fest.n} of \Q{prev.fest.of}) but in few ritual manuscripts
(\Q{prev.rit.n} of \Q{prev.rit.of}) or orphans (\Q{prev.orph.n} of \Q{corpus.orphans_used}) \citep[14]{hfrbasiscorpus}.

Classification uses only the transliteration layer; the analyses serve the word categories
(Section~\ref{sec:method}). Some words
have no analysis. This is often the case in the Luwian rituals. Such a word takes the lemma that
TLH\textsuperscript{dig} gives the same spelling elsewhere in the corpus, but only if all those
occurrences agree. For a Luwian spelling, it takes the unique lemma given in the Digital
Philological-Etymological Dictionary of the Minor Anatolian Corpus Languages \citep{ediana}. Each
filled lemma records the passage it comes from.

Each tradition is defined by a set of compositions (Table~\ref{tab:traditions}). Their manuscripts
with at least 17 legible words \citep{gordin2025matters} are the \term{reference manuscripts}, the
labelled examples against which every fragment is compared.

\paragraph{Damage and restoration.}
TLH\textsuperscript{dig} prints the editors' restorations next to what survives on a tablet. Since restorations are
often made from a duplicate, counting them would let the editor's expectation decide the class
of a fragment. With restorations, for example, the orphan
KBo 57.54 goes to the Luwian rituals because of the title \textsuperscript{MUNUS}ŠU.GI, restored
both times it appears; on KBo 24.8 the same title is visible. Of the \Q{AC.onlyA} orphans assigned
only with restorations, \Q{AC.onlyA.luwian} go to the Luwian rituals, \Q{AC.onlyA.luwian.sugi} of
them on a restored \textsuperscript{MUNUS}ŠU.GI. I thus count only the signs visible on the tablet. A word counts if
at least half its signs survive, or if the same word survives at least half-preserved elsewhere in
the same text. Sign sequences never span a missing sign. This text (\term{without restorations})
is used throughout; the editors' full text (\term{with restorations}) serves as a comparison. Results
are in the supplementary material.\footnote{Code, data and results: \url{https://doi.org/10.5281/zenodo.25793614}}

\paragraph{Orphans.}
The orphans, the unlabelled test items, come from \CTH{470}, the bin for rituals, whose
traditions the method models, and from the EBo fragments, which have never been assigned. They number
\Q{orph.orphans_total} in all (EBo fragments filed under \CTH{470} counted once); \Q{corpus.orphans_used} of them have at least five legible words
and are scored, with a median of \Q{corpus.orphan_median} words. Orphans are never used for
training.

\paragraph{Reference traditions.}
\Q{trad.Countword} ritual and festival traditions are identified in Hittite cuneiform scholarship
(Table~\ref{tab:traditions}). The Hurrian festival groups follow \citet[Table~3]{gordin2025matters};
the Luwian and Palaic festivals follow HFR \citep{hfr}. The
ritual traditions are the Kizzuwatna rituals as delimited by \citet{miller2004studies}; the
western rituals, namely, the augur rituals \citep{bawanypeck2005auguren} and those whose colophon
names Arzawa or Ḫapalla; the Luwian rituals of Puriyanni and Kuwattalla \citep{yakubovich2023luwili};
and the Hattian cult layer, as \citet{klinger1996hattische} calls the Hattian stratum of the state
cult. The Ambazzi rituals stay outside the reference and are tested separately
(Section~\ref{sec:recovery}). The rituals of \CTH{390}--469,
which no comprehensive study covers, are classified like orphans. For \CTH{701}, the subgroups of \citet{salvini1986chs} serve as partial
ground truth.

\begin{table*}[t]
  \centering
  \scriptsize
  \setlength{\tabcolsep}{3pt}
  \begin{tabular}{@{}l >{\raggedright\arraybackslash}p{30mm} l l r@{}}
    \toprule
    Tradition & CTH & Most-cited study & First $\rightarrow$ latest study & $n$ \\
    \midrule
    \input{generated/tab_traditions_wide.tex} 
    \bottomrule
  \end{tabular}
  \caption{Reference traditions, their studies, and the number of reference manuscripts with 17
    or more legible words. Most-cited study: the study most cited on the tradition's manuscripts
    in the Mainz Konkordanz \citep{konkordanz}, general reference works set aside; then the first
    and the latest study cited there. CTH numbers follow the Portal CTH \citep{cthportal}.}
  \label{tab:traditions}
\end{table*}

%% ==========================================================================================
\section{Method}
\label{sec:method}

\begin{figure*}[!t]
  \centering
  \includegraphics[width=0.86\linewidth]{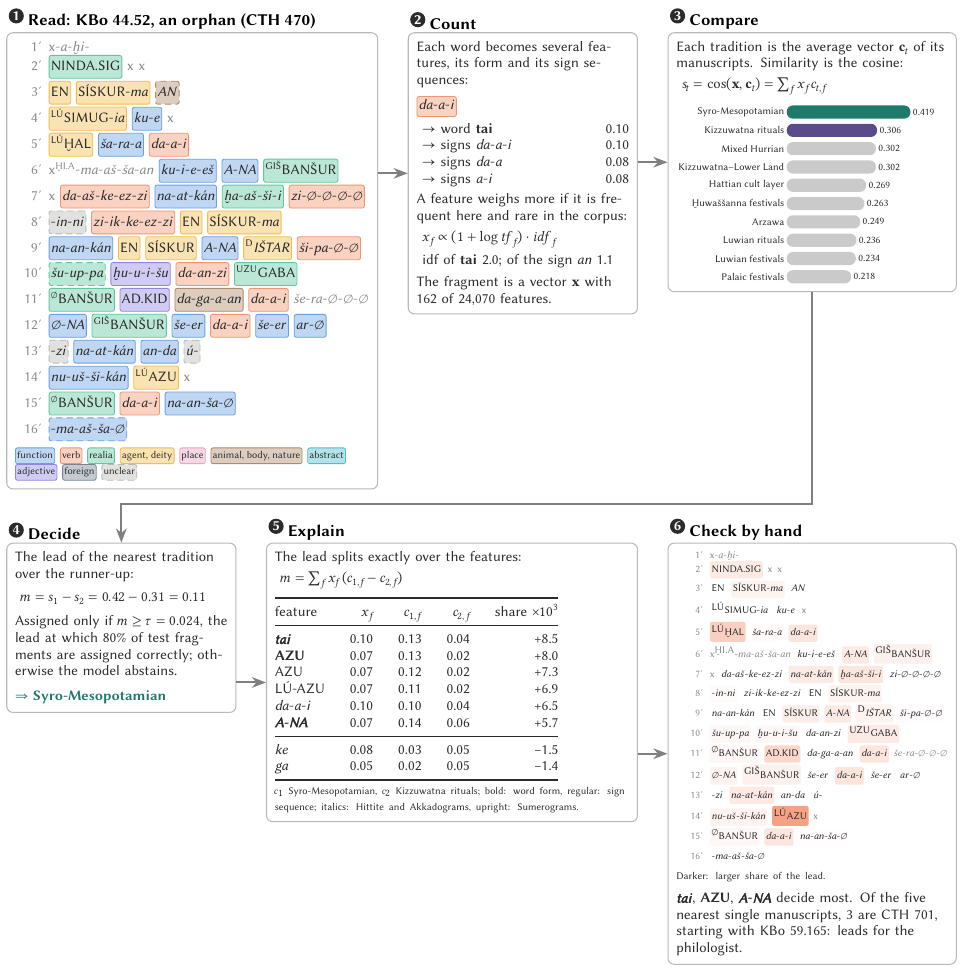}
  \caption{The QTM pipeline through a worked example: the orphan \C{txtid} (filed under \CTH{\C{filed}} in TLH\textsuperscript{dig} 0.4)
    from its text to its assignment. (1) The words that count, by word category (grey: not
    counted; $\emptyset$: a sign not on the tablet). (2) Word and sign features, weighted by tf-idf.
    (3) Cosine similarity to each tradition's centroid. (4) The margin against $\tau$. (5) The margin
    split over its features. (6) The same split on the text, and the closest manuscripts.}
  \label{fig:case}
\end{figure*}

QTM has four steps: represent, compare, decide or abstain, and explain. Figure~\ref{fig:case}
follows a second orphan, \C{txtid} (\C{words} legible words, filed under \CTH{\C{filed}}), through
every step with real values.

\paragraph{Representing and comparing.}
Each manuscript is a vector $x$ of tf-idf weights \citep{salton1988weighting} over two kinds of
features: word unigrams, the normalised word forms, which stand for \term{what} is written, and sign
n-grams, sequences of one to three signs within a word, which stand for \term{how} it is written.
Weights are sublinear, each vector has unit length, and features found in fewer than two manuscripts
are dropped. Each tradition $k$ is represented by its centroid $c_k$, the mean of its reference
manuscripts scaled to unit length, and a fragment's score for $k$ is the cosine similarity
$s_k=x\cdot c_k$.

\paragraph{Deciding or abstaining.}
Let (1) and (2) be the two best-scoring traditions. The \term{margin} is
\begin{equation}
  m = s_{(1)}-s_{(2)} = \textstyle\sum_f x_f\,(c_{(1),f}-c_{(2),f}).
  \label{eq:margin}
\end{equation}
The fragment is assigned to (1) if $m\geq\tau$; otherwise the model abstains. The threshold $\tau$
is set on held-out data, not by hand: reference manuscripts are cut into random windows of 3 to 40
words, as short as the orphans, and $\tau$ is the smallest margin at which these windows reach
\Q{E2.precision} precision ($\tau=\Q{E2.margin}$). \C{txtid} is nearest to the \C{topshort}
tradition with a margin of \C{margin}, well above $\tau$, so it is assigned. To my knowledge it has
not been assigned before \citep[46f.]{roszkowska2007kbo44}, so this is a new proposal for
philologists to test.

\paragraph{Explaining a decision.}
Each term of Equation~\ref{eq:margin} is one feature's contribution to the decision: positive terms
favour the assigned tradition, negative ones the runner-up. The explanation is therefore exact and
part of the model \citep{rudin2019stop}, not a post-hoc approximation such as LIME or SHAP
\citep{ribeiro2016lime,lundberg2017shap}. Summing the terms by word category shows what an
assignment rests on, and the largest terms are words a philologist can verify. For \C{txtid} they
are the verb \textit{tai} (\textit{da-a-i} `puts'), the title of the AZU priest and the
preposition \textit{A-NA} (Figure~\ref{fig:case}, panels 5--6).

\paragraph{Validation.}
Each reference manuscript is removed from its own centroid and classified again
(leave-one-manuscript-out), against the largest tradition and shuffled labels (200 permutations).

\paragraph{Word categories.}
Word categories play no part in classification; they show afterwards what a decision rests on. I use
the categories in \citet[Table~4]{gordin2025matters} and group other nouns by meaning (places,
nature, abstract nouns, adjectives, measures, numbers). Rules use the determinative, language tag and
analysis \citep[13]{hfrbasiscorpus}; nouns are classed by the German
dictionary gloss of their lemma \citep[6f.]{hfrannotation}. The gloss mapping was first drafted with a large language model (Claude Opus 5.5, Anthropic, Nov.\ 2026)
and then checked against the Open German WordNet
\citep{siegel2021odenet}, by \Q{sense.rules} context rules checked in the dictionaries
\citetext{\citetalias{chd}; \citetalias{cad}; \citetalias{cda}; \citetalias{tischler2001hhw};
\citetalias{tischler1977heg}}, and by an audit of \Q{wc.audit.n} words
(\Q{wc.audit.after.corpus} correct). The list and the rules are released.

\begin{table*}[t]
  \centering
  \scriptsize
  \setlength{\tabcolsep}{5pt}
  \begin{tabular}{@{}l rrrr l@{}}
    \toprule
    Tradition & $n$ & recall & comp. & orph. & decided by \\
    \midrule
    \input{generated/tab_summary.tex} 
    \bottomrule
  \end{tabular}
  \caption{Per tradition: reference manuscripts ($n$), leave-one-manuscript-out recall,
    compositions that return to the tradition when held out whole (comp.,
    Section~\ref{sec:recovery}), orphans assigned (orph., Section~\ref{sec:orphans}), and the word
    category that carries the largest share of the decision (Section~\ref{sec:decision}; not
    shown below ten correctly classified manuscripts).}
  \label{tab:summary}
\end{table*}

\section{Results}
\label{sec:results}

\subsection{How accurate, and on how short a fragment?}
\label{sec:validation}
QTM classifies most manuscripts correctly. Held out one at a time, \Q{E1.both.acc} of
the reference manuscripts are classified correctly, against \Q{E1.both.majority} for the largest
tradition and \Q{E1.both.null_mean} for shuffled labels. Recall ranges from \Q{trad.minrecall} to
\Q{trad.maxrecall} (Table~\ref{tab:summary}); it is lowest for the Syro-Mesopotamian tradition and the mixed
Hurrian groups. Text restorations change little (\Q{A.E1.both.acc}). Inside \CTH{701}, QTM also
recovers the subgroups of \citet{salvini1986chs} well above chance (\Q{E3.both.acc} against
\Q{E3.both.majority}).

\begin{table}[t]
  \centering
  \scriptsize
  \setlength{\tabcolsep}{3pt}
  \begin{tabular}{@{}l rr rrr r@{}}
    \toprule
    Classifier & acc. & bal. & 5 w. & 10 w. & 17 w. & kept \\
    \midrule
    \input{generated/tab_baselines_lin.tex} 
    \bottomrule
  \end{tabular}
  \caption{Classifier comparison (\Q{B.folds}-fold cross-validation): accuracy and balanced
    accuracy (bal.) on whole manuscripts, accuracy on windows of 5, 10 and 17 words (w.), and the
    share of windows kept at 80\% precision. Window accuracies differ slightly from
    Figure~\ref{fig:size}, which holds out one manuscript at a time. Details in
    Appendix~\ref{sec:baselines}.}
  \label{tab:baselines}
\end{table}

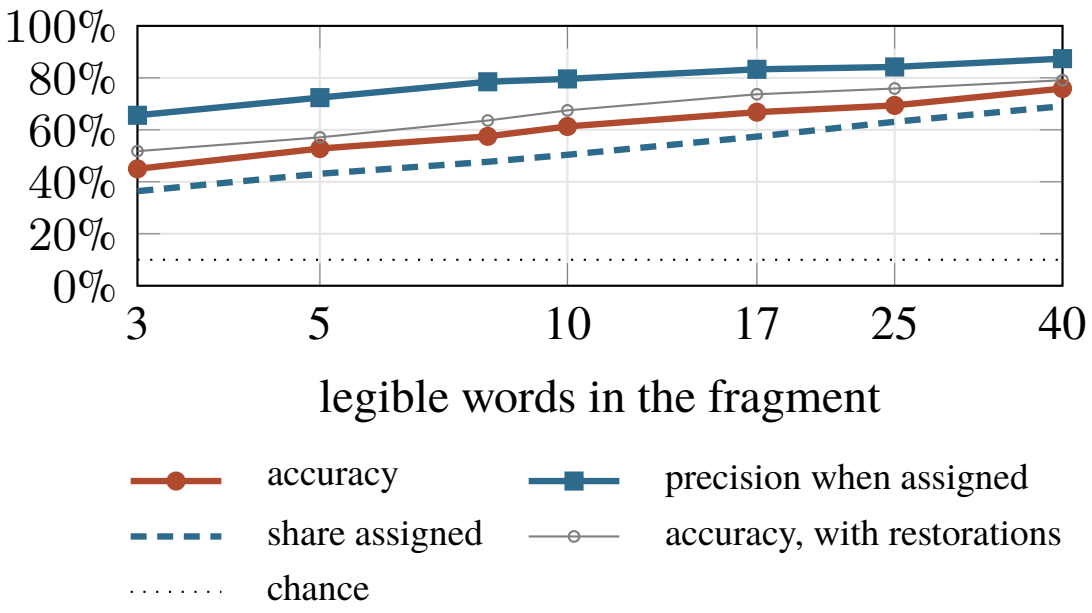
\begin{figure}[t]
  \centering
  \begin{tikzpicture}
    \begin{axis}[width=\columnwidth, height=33mm, xmode=log, log basis x=10,
      xtick={3,5,10,17,25,40}, xticklabels={3,5,10,17,25,40}, xmin=3, xmax=40,
      ymin=0, ymax=100, ytick={0,20,40,60,80,100}, yticklabel={\pgfmathprintnumber{\tick}\%},
      xlabel={legible words in the fragment}, font=\footnotesize,
      legend style={at={(0.5,-0.60)}, anchor=north, font=\scriptsize, draw=none, legend columns=2, column sep=6pt},
      legend cell align=left, grid=major, grid style={gray!20}]
      \addplot[very thick, color={rgb,255:red,176;green,74;blue,46}, mark=*, mark size=1.2pt]
        table[x=k, y=accC] {generated/fragment_size.dat};
      \addlegendentry{accuracy}
      \addplot[very thick, color={rgb,255:red,46;green,106;blue,140}, mark=square*, mark size=1.2pt]
        table[x=k, y=precC] {generated/fragment_size.dat};
      \addlegendentry{precision when assigned}
      \addplot[very thick, densely dashed, color={rgb,255:red,46;green,106;blue,140}]
        table[x=k, y=placedC] {generated/fragment_size.dat};
      \addlegendentry{share assigned}
      \addplot[thin, color=gray, mark=o, mark size=1pt]
        table[x=k, y=accA] {generated/fragment_size.dat};
      \addlegendentry{accuracy, with restorations}
      \addplot[thin, dotted, color=black, domain=3:40] {100/\Q{trad.count}};
      \addlegendentry{chance}
    \end{axis}
  \end{tikzpicture}
  \caption{Fragment size: windows cut from held-out reference manuscripts, without restorations
    unless marked. Accuracy is computed over all windows. Precision is computed only over the windows
    that are assigned, meaning those where the top tradition leads the next by more than
    $\tau=\Q{E2.margin}$. Share assigned: the share of windows that are assigned.}
  \label{fig:size}
\end{figure}

\paragraph{Short fragments}
are harder, but not hopeless (Figure~\ref{fig:size}). Windows of three words are
classified correctly about \Q{E2.both.k3} of the time, ten words \Q{E2.both.k10}, against a chance
level of \Q{chance}. Abstention is what makes short fragments usable: above the threshold, about
half of the windows are assigned, and \Q{E2.precision} of those are right.

\paragraph{Robustness.}
Accuracy falls only slightly on spellings alone (Appendix~\ref{sec:spellings}), and is
\Q{UA.acc} on TLH\textsuperscript{dig}'s Unicode cuneiform, where all orphans assigned by both versions go to the same tradition
(Appendix~\ref{sec:unicode}). Nor do the assignments reflect script date: labels shuffled only among
manuscripts of the same script period reach \Q{D.null.within} against \Q{D.acc}, and New Script
centroids classify \Q{D.NStoold.acc} of the Old and Middle Script manuscripts correctly
(Appendix~\ref{sec:dating}).

\paragraph{Other classifiers.}
On the same features and folds, logistic regression and a linear SVM are \Q{B.logreg.gain} and
\Q{B.svm.gain} points more accurate than QTM (Table~\ref{tab:baselines}). Their balanced accuracy,
which weighs the small traditions equally, is about the same (\Q{B.logreg.balanced_acc} and
\Q{B.svm.balanced_acc}, against \Q{B.centroid.balanced_acc}). But its weights are learned to separate the traditions, and
\Q{B.so.svm_negative_weight_share} of them are evidence against a tradition. QTM's terms are
differences between what two traditions write on average, the comparison a philologist makes. I
therefore keep QTM as the main model and release the SVM's assignments as a second opinion. Where
both assign an orphan, they agree in \Q{B.so.same_share} of cases.

\subsection{Do the scholarly groupings hold?}
\label{sec:recovery}
Most do: \Q{E10a.compositions_correct} of \Q{E10a.compositions} compositions held out whole return
to their tradition (Table~\ref{tab:summary}). Holding out single manuscripts overstates accuracy,
because other copies of the same composition stay in training; holding out whole compositions
tests the groupings themselves. The Hattian cult layer, the
Ḫuwaššanna festivals, the Luwian rituals and the Kizzuwatna rituals are recovered as groups. The
four spheres of \citet{gordin2025matters}, the three Hurrian groups and the Ištanuwa and Lallupiya
festivals, are recovered only in part, and the Palaic festivals and the western rituals hardly:
their manuscripts resemble each other as copies of the same compositions, but the compositions
share little distinctive profile. The rituals of the AZU priest, held out whole, go to the
Kizzuwatna rituals: in vocabulary, they are closest to them. A group not recovered is not shown wrong, only
without evidence in spellings and words.

\paragraph{A contested attribution.}
The Ambazzi rituals (\CTH{\Q{E10b.cths}}) have been read as western because of their Luwian
elements \citep{christiansen2006ambazzi}. Against random sets of unclaimed rituals, they come
second closest to the western rituals ($p\Q{E10b.claim.p}$), after the Kizzuwatna rituals: the
western reading is plausible, not proven.

\subsection{Which features decide?}
\label{sec:decision}
Traditions differ in whom and what they name, not in how words are spelled. Each feature group
alone classifies well above the largest class: foreign words \Q{E7.foreign.acc}, logograms
\Q{E7.logograms.acc}, Hittite vocabulary \Q{E7.lexicon.acc} (Appendix Table~\ref{tab:layers}). On words attested in more
than one spelling, keeping the spellings classifies no better than reducing each word to its
normalised form (\Q{E7.spelling.acc} against \Q{E7.collapsed.acc}). Removing function words makes no
difference; removing foreign words or agents lowers accuracy the most.

\paragraph{An assignment's supporting evidence.}
Decomposing each margin into the share each word contributes answers an obvious worry: that common
particles like \textit{nu} drive the result. Words found in at least a quarter of the reference manuscripts make
up \Q{E11b.common.similarity} of the similarity but only \Q{E11b.common.ref} of the decision,
because every tradition's profile contains them. The decision rests above all on agents and deities
(\Q{E11a.decision.agentsanddeities}), then on realia and foreign words. Each tradition has its own
decisive category (Table~\ref{tab:summary}): realia for the Kizzuwatna and western rituals and two
Hurrian groups, agents and deities for the other festivals and the Hattian cult layer, and foreign
words for the Luwian rituals.

\subsection{The orphans}
\label{sec:orphans}
QTM assigns \Q{E5.assigned} of the \Q{corpus.orphans_used} orphans, \Q{E5.top.share} of them to the
\Q{E5.top}. For each, the release lists the five most similar compositions as candidate
parallels and the twenty most similar manuscripts as candidate duplicates or joins; a known duplicate is among the twenty in \Q{KJ.duplicate.top20.share} of cases, a known join in
\Q{KJ.join.top20.share} (Appendix~\ref{sec:joins}).

\paragraph{Laroche's bins.} Beyond the orphans, QTM classifies every manuscript filed under
Laroche's residual bins and assigns \Q{rel.all.placed} of the \Q{rel.all.texts}; the release gives
each its deciding words and candidates. The model is never told a bin's genre, yet
\Q{rel.500.to_kizzuwatna_hurrian.share} of the assigned fragments of \CTH{500} (Kizzuwatna rituals)
go to the Kizzuwatna rituals or the Hurrian groups, confirming Laroche's filing (Appendix
Table~\ref{tab:bins}). A fixed set of classes always names one \citep{koppel2011wild}: windows from
\Q{E9.genres.count} other genres, such as myths and oracles, pass the margin in
\Q{E9.genres.placed.lo}--\Q{E9.genres.placed.hi} of cases. Adding these genres as classes flags
\Q{E9.orph.outside} orphans as candidates for re-filing.

\subsection{What does the corpus group by without labels?}
\label{sec:groupings}
The texts group by tradition first. I cluster the manuscripts without labels and measure how well the clusters reproduce each grouping by the adjusted mutual
information (AMI: 0 for chance, 1 for identity; \citealp{vinh2010information}). On spellings, the
clusters follow the traditions most closely (AMI \Q{G.traditions.signs}); genre does much worse on
the same manuscripts (\Q{G.genrereference.signs}). Over the whole corpus, where most texts
have no tradition, genre leads (\Q{G.genre.signs}), then compositions (\Q{G.composition.signs}), then scribes
(\Q{G.scribe.signs}). Script date leaves almost no trace (\Q{G.scriptdate.signs};
Appendix Table~\ref{tab:groupings}).

\paragraph{Scribes.}
Signed manuscripts come from \citet[52--73]{gordin2015scribal}, with each scribe's family line
and circle, and from the Konkordanz (Appendix~\ref{sec:groupingsapp}). Of \Q{S.mssofscribes2plus} manuscripts by \Q{S.scribes2plus}
scribes, QTM classifies \Q{S.scribe.both.acc} by their scribe, against
\Q{S.scribe.both.nullwithincomposition} with labels shuffled among copies of the same composition
(Table~\ref{tab:scribes}): a scribe is recognised beyond the texts he copied, but far less reliably
than a tradition. Closely related scribes also write alike: the spelling distance grows from the
same scribe through the same family line and circle to different circles (Mantel test,
$r=\Q{S.mantel.signs.free}$, $p\Q{S.mantel.signs.free.p}$; \citealp{mantel1967detection}), also
without pairs of the same composition ($p\Q{S.mantel.signs.nosamecomposition.p}$).

\subsection{Do the traditions form larger groups?}
\label{sec:tree}
\begin{figure}[t]
  \centering
  \tikzset{every picture/.append style={yscale=0.9}}%
  \input{generated/tree_fig.tex}
  \caption{The tree of the traditions. Grey: support of each branching, the share of \Q{T.boot} resamples of the features in which it recurs (\%). Red boxes:
    orphans assigned only to the group below a branching; right column: orphans assigned to each
    tradition.}
  \label{fig:tree}
\end{figure}
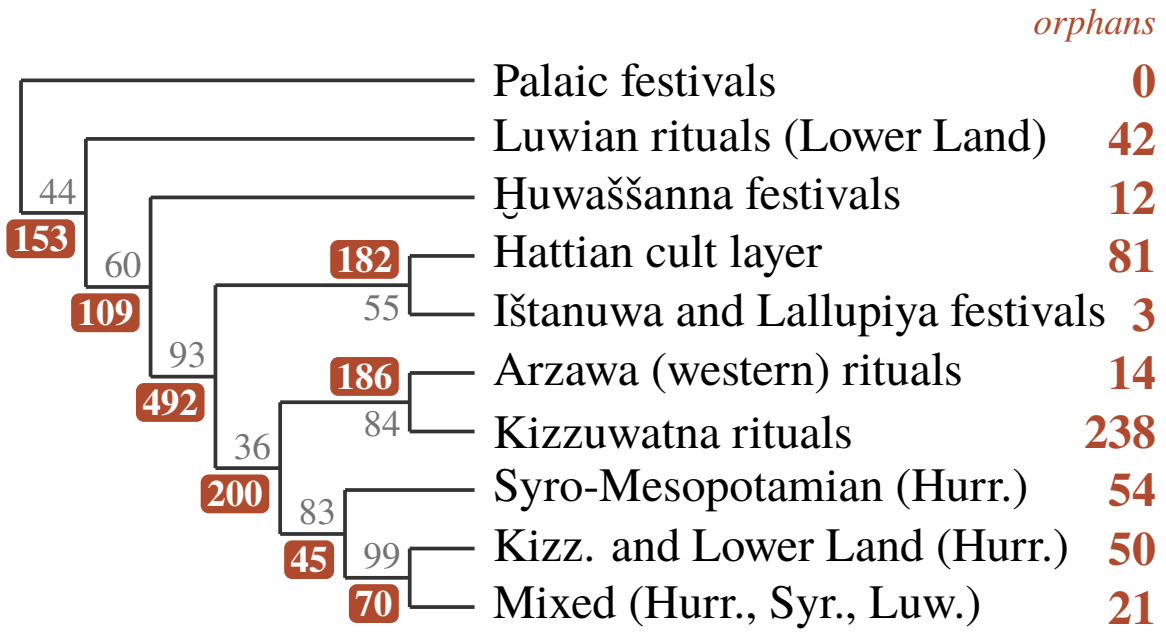

Yes, but not by language. Clustering the traditions' centroids gives the tree in
Figure~\ref{fig:tree} (average linkage on cosine distance, over the features found in fewer than a
quarter of the reference manuscripts). Three traditions stand apart: the Palaic festivals,
the Luwian rituals and the Ḫuwaššanna festivals. The other seven form one group
(\Q{T.sup.core} support), which splits into the Hattian cult layer with the Ištanuwa and Lallupiya
festivals, and the rituals of Kizzuwatna and the west with the Hurrian groups. The Kizzuwatna and
the western rituals pair (\Q{T.sup.kizzwest}), and the three Hurrian groups form one branch
(\Q{T.sup.hurrian3}). Of the four
spheres, only the three Hurrian ones hold together; the Luwian festivals go with the Hattian cult
layer, not with the Luwian rituals. Compositions nest less neatly (Appendix~\ref{sec:treeapp}). Scribes cut
across the tree: of the \Q{T.scr.scribes_2plus} signed scribes with two or more manuscripts of
known tradition, \Q{T.scr.scribes_several_traditions} copied more than one tradition, and
\Q{T.scr.scribes_across_main_split} of them traditions on different main branches (small
numbers).

\paragraph{Classifying down the tree.}
When QTM abstains, a fragment descends the tree: at each branching it is compared with the centroids of the two
branches, and it goes on only if one leads by a margin calibrated as before, at
\Q{E2.precision} precision on held-out windows ($\tau_b=\Q{T.taub}$). It is assigned to the
deepest group it reaches. On the windows, \Q{T.val.tradition} are assigned to a tradition and
\Q{T.val.group} more to a group, of which \Q{T.val.prec.group} are right (the true tradition is in
the group; \Q{T.val.prec.pair} for groups of two). Of the \Q{T.orph.scored} orphans,
\Q{T.orph.tradition} are assigned to a tradition and \Q{T.orph.group} more to a group,
\Q{T.orph.group_upto5} of them to a group of five traditions or fewer.

\section{Discussion and conclusion}
\label{sec:discussion}

\paragraph{Genre before origin.}
The unclaimed rituals of \CTH{390}--469 go
mostly to the Kizzuwatna rituals and the Hurrian groups
(\Q{rel.residue.to_kizzuwatna_hurrian.share}), whatever their origin, and most festival fragments
of \CTH{670} to the Hattian cult layer (\Q{rel.670.top.n} of \Q{rel.670.placed}; Appendix
Table~\ref{tab:bins}). The tree points the same way (Section~\ref{sec:tree}). As the only class
built from the great state festivals, it may stand for the state cult of Ḫattuša rather than for a
Hattian origin.\looseness=-1

\paragraph{Trees of traditions.}
The manuscripts of the rituals of the AZU priest share deity names, offering terms and Hurrian
recitations, which I call the tradition's \term{archetype}; each manuscript preserves part of that
vocabulary, spelled in its scribe's habits, and is a \term{witness} to it. QTM recognises the
archetype; scribes leave a weaker signal (Section~\ref{sec:groupings}). The tree
adds the levels above: from the root it runs from groups of traditions to the tradition (the
archetype), the composition, the manuscript (the witness) and the scribe. Like a stemma in computer-assisted stemmatology \citep{roos2009stemmatology}, it is built from
shared features, but it records shared vocabulary, not descent: a branch says that traditions
share what they name, not that one was copied from the other.\looseness=-1

\paragraph{Conclusion.}
A model cannot read a broken tablet as a philologist does, but it can compare a fragment with every
manuscript of every tradition at once, abstain with a measured error when the evidence is too thin,
and show the words each assignment rests on. It turns orphans into hypotheses that can be checked,
resting mostly on the practitioners, deities and ritual objects the scribes recorded. The same tests apply to any scholarly grouping of a fragmentary corpus. Here I
am taking a first step towards computationally aided reconstruction of Hittite
textual histories.\looseness=-1

\section*{Limitations}
The study rests on one kind of digital edition for each text, whose analyses are mostly automatic, and on lemmas
transferred from the same spelling, which assumes one lemma per spelling. Several traditions are
small (the smallest has \Q{trad.smallest.n} manuscripts). The traditions come from the literature:
the method tests them but cannot find a new one. The meaning classes rest on a model-drafted gloss
mapping, checked against WordNet and on a sample, not in full. The candidate parallels, duplicates and joins
are tested only on pairs the Konkordanz records; how many flagged candidates are false is not
measured. Confounds can inflate accuracy on cuneiform \citep{chen2024classification}; here, dates are script dates of the copies, not of the compositions, and for the small
festival groups date and tradition cannot be separated (Appendix~\ref{sec:dating}). The scribal test rests on
\Q{S.mssofscribes2plus} signed manuscripts, most of them festival texts of the late Empire, and
the Konkordanz's writings of scribal names were matched to \citet{gordin2015scribal} by hand.
Pretrained language models were not fine-tuned for the task; a model trained on Hittite
\citep{yavasan2025clay} is a natural candidate. Such stronger classifiers, with ways to explain them, are left for future work: this paper first establishes a robust and
explainable baseline that works as historical scholarship does, by comparing a text with known
examples.

\section*{Ethics statement}
The corpus is openly licensed. A language model (Claude, Anthropic) was used to write and run the
analysis code, to draft the gloss list and the context rules described in
Section~\ref{sec:method}, to draft the text and to check the references. The author reviewed all of
it and takes full responsibility for the content.

\section*{Acknowledgments}
I thank Charles Steitler for organising the workshop \emph{AI: Potential for Reconstruction and
Analysis of Cuneiform Texts} (Akademie der Wissenschaften und der Literatur, Mainz, 18 November
2026), where preliminary results of this paper were presented. I also thank Gerfrid G.\,W.\
Müller and Daniel Schwemer.

\bibliography{references}

\appendix

\section{Laroche's residual bins}
\label{sec:bins}
Table~\ref{tab:bins} classifies every manuscript filed under the residual bins, as in the supplementary
dataset (without restorations). The spheres group the reference traditions: the Kizzuwatna rituals
with the three Hurrian groups; the Hattian cult layer and the Ištanuwa and Lallupiya, Ḫuwaššanna and Palaic festivals; and the
western and Luwian rituals. Manuscripts that TLH\textsuperscript{dig} files under two CTH numbers
count in both.

\begin{table}[h]
  \centering\footnotesize
  \setlength{\tabcolsep}{2.5pt}
  \begin{tabular}{@{}>{\raggedright\arraybackslash}p{26mm} rr rrr@{}}
    \toprule
    Bin & mss. & assigned & Kizz./ & Anat. & west. \\
        &      &        & Hurr.  & fest. & rit. \\
    \midrule
    \input{generated/tab_bins.tex} 
    \bottomrule
  \end{tabular}
  \caption{Laroche's residual bins: manuscripts, those assigned, and the share of assignments per
    sphere of traditions.}
  \label{tab:bins}
\end{table}

\section{Classifier comparison}
\label{sec:baselines}
Table~\ref{tab:baselines} (Section~\ref{sec:validation}) compares QTM's nearest centroid with other classifiers on the same
\Q{E1.both.n} reference manuscripts and the same stratified \Q{B.folds}-fold split. Logistic
regression and a linear SVM use the same tf-idf features (a multi-class SVM over tf-idf sign
n-grams also assigns proto-cuneiform tablets to account types; \citealp{zadworny2025assignment}); their regularisation strength is chosen
once by 3-fold cross-validation. Windows of 5, 10 and 17
words are cut from manuscripts of at least \Q{B.windows.minwords} words. Each model leaves a window
undecided when its top class leads the runner-up by less than a threshold set, as for QTM
(Section~\ref{sec:method}), to reach 80\% precision; ``kept'' is the share of windows it assigns.

The linear SVM is the most accurate, and it keeps more short windows at the same precision. It is
also linear, so its decision splits exactly over the words. But its weights are learned to separate
the traditions, not to describe them: \Q{B.so.svm_negative_weight_share} of them are negative,
that is, evidence against a tradition. In both models some of a fragment's features favour the
runner-up. On the orphans each model assigns, these are on average \Q{B.so.svm_features_against_share}
of the features for the SVM and \Q{B.so.qtm_features_against_share} for QTM, and the evidence against
amounts to \Q{B.so.svm_against_to_for_mass} of the evidence for in the SVM, against
\Q{B.so.qtm_against_to_for_mass} in QTM. QTM's terms are differences
between what two traditions write on average, the comparison a philologist makes when weighing a
fragment against known manuscripts. Where both assign an orphan (\Q{B.so.both}), they agree in
\Q{B.so.same_share} of cases, and \Q{B.so.top10shared} of their ten most decisive features are, on
average, the same. I therefore keep the centroid and release the SVM's assignments, with the five
words that support each most, as a second opinion in the supplement: the SVM assigns
\Q{B.so.svm_assigned} orphans, QTM \Q{B.so.qtm_assigned}.

\section{Each feature group alone}
\label{sec:layersapp}
Table~\ref{tab:layers} gives the accuracy of each feature group alone (Section~\ref{sec:decision}).

\begin{table}[h]
  \centering
  \footnotesize
  \setlength{\tabcolsep}{3pt}
  \begin{tabular}{@{}>{\raggedright\arraybackslash}p{32mm} rrrr@{}}
    \toprule
    Feature group & $n$ & maj. & shuf. & acc. \\
    \midrule
    \input{generated/tab_layers.tex} 
    \bottomrule
  \end{tabular}
  \caption{Each feature group alone: leave-one-manuscript-out accuracy, with the majority (maj.) and
    shuffled-label (shuf.) baselines. $n$: manuscripts with at least one feature of the group.}
  \label{tab:layers}
\end{table}

\section{Spellings only, with every manuscript}
\label{sec:spellings}
Even with the fills, not every word has an analysis. I therefore repeat the
leave-one-out evaluation on sign n-grams alone, where every legible word counts, once with the
analysed manuscripts only and once with all manuscripts of 17 or more legible words
(analysed only and all manuscripts). The reference grows from \Q{R1.A.n} to \Q{R1.B.n} manuscripts, and
overall accuracy falls from \Q{R1.A.acc} to \Q{R1.B.acc}, because most traditions gain
manuscripts that are harder to classify. The Luwian
rituals grow from \Q{R1.A.luwianritualspuriyannikuwattalla.n} to
\Q{R1.B.luwianritualspuriyannikuwattalla.n} manuscripts and their accuracy from
\Q{R1.A.luwianritualspuriyannikuwattalla.acc} to \Q{R1.B.luwianritualspuriyannikuwattalla.acc};
the western rituals from \Q{R1.A.arzawawesternrituals.n} to \Q{R1.B.arzawawesternrituals.n}
(\Q{R1.A.arzawawesternrituals.acc} to \Q{R1.B.arzawawesternrituals.acc}).

\section{The cuneiform layer}
\label{sec:unicode}
I repeat the evaluation on TLH\textsuperscript{dig}'s Unicode cuneiform, which gives the signs without the
editors' readings (analysed manuscripts only). Without word division, each line is a sequence of
signs, cut at broken signs, and I count sign 1--3-grams: accuracy is \Q{UA.acc}, against
\Q{UA.translit.acc} for the transliteration on the same reference; \Q{UA.placed} of
\Q{UA.scored} orphans are assigned (\Q{UA.translit.placed} from the transliteration), and all
\Q{UA.both} assigned by both go to the same tradition. With word division, carried over from the
transliteration where a line's sign count matches (\Q{U.align} of lines), accuracy falls to
\Q{UB.acc}; more orphans are assigned (\Q{UB.placed}), and of the \Q{UB.both} assigned by both,
\Q{UB.same} agree. The readings thus add little to classification, while word division that cannot be
aligned adds noise. The Unicode strings include restored signs, and the margin was set
on the transliteration. KBo 44.52 goes to the \Q{UA.kbo4452} tradition in both runs.

\section{Script date}
\label{sec:dating}
The Konkordanz dates \Q{D.dated.share} of the reference manuscripts by their script
(\Q{D.OS} Old, \Q{D.MS} Middle, \Q{D.NS} New Script; \Q{D.unknown} undated). Script date is the
date of the copy, not of the composition, and joined manuscripts take the date of their first
piece. Tradition and period are associated (Cramér's $V=\Q{D.cramer}$), but the classification
survives every way of holding date fixed (Table~\ref{tab:dating}). Date leaves a trace inside the
traditions: the words tell Middle from New Script better than labels shuffled within each
tradition (balanced accuracy \Q{D.g.bacc} against \Q{D.g.null}). For each of the
\Q{D.eta.n} orthographic rates of Table~\ref{tab:layers}, tradition explains more of the variance
than period in \Q{D.eta.traditionwins}; period explains at most \Q{D.eta.periodwithinmax} once
each tradition's mean is removed. The scribal habits these rates measure are therefore not mainly
chronological. Across periods the small festival groups are weakest: the older Palaic
manuscripts (\Q{D.NStoold.palaicfestivals} assigned to Palaic) go to the Hattian cult layer, and
\Q{D.NStoold.luwianfestivalsistanuwalallupiya} older Ištanuwa and Lallupiya manuscripts stay in
their group. For these groups, date and tradition cannot be separated with the present reference.

\begin{table}[h]
  \centering
  \footnotesize
  \setlength{\tabcolsep}{3pt}
  \begin{tabular}{@{}>{\raggedright\arraybackslash}p{50mm} rr@{}}
    \toprule
    Test & $n$ & acc. \\
    \midrule
    \input{generated/tab_dating.tex} 
    \bottomrule
  \end{tabular}
  \caption{Script date as a rival explanation: leave-one-manuscript-out accuracy unless a test
    names its training set. Older: Old and Middle Script.}
  \label{tab:dating}
\end{table}

\section{Groupings and scribes}
\label{sec:groupingsapp}
Table~\ref{tab:groupings} compares the clusters with each grouping, on the manuscripts that carry
it (17 or more legible words; classes with one manuscript left out). Spellings are sign
sequences, words are word forms, and categories are the shares of the word categories of
Section~\ref{sec:method}. Clustering is k-means with as many clusters as the grouping has classes, on the tf-idf rows reduced to 100 dimensions; each AMI is the mean of five runs. Testing a scholarly grouping against clusters found without labels has also been done for the sources of Genesis and Exodus \citep{yoffe2023statistical}. Genre is taken from the
sections of the catalogue, once from TLH\textsuperscript{dig}'s CTH number and once from the number
the Konkordanz now gives; the two agree on the section for \Q{G.konk.samesection} of
manuscripts. Script dates are the Konkordanz's (Appendix~\ref{sec:dating}).

The scribes come from \citet[§2.2]{gordin2015scribal}, whose list I transcribed, and from the
scribes the Konkordanz names in its notes. Where both name a scribe, they agree for
\Q{S.bookkonkordanzsamescribe} of \Q{S.bookkonkordanzcompared} manuscripts; logographic and
broken writings of a name were matched by hand and are released with the data. Family lines and
circles follow the sections of the book's prosopography (its chapters 5 and 6); a Konkordanz scribe
joins them only if the book names him and the tablet is in New Script.
\Q{S.signedintlhdig} signed manuscripts are in TLH\textsuperscript{dig}. Table~\ref{tab:scribes}
gives their classification. The shuffle within a composition keeps whatever a scribe's choice of texts
explains. As with the traditions, keeping a word's spelling adds nothing over its normalised form
(\Q{S.scribe.layer.spelling} against \Q{S.scribe.layer.collapsed}). The prosopographical
correlation holds within each genre ($p\Q{S.mantel.signs.withingenre.p}$) and on word forms
($r=\Q{S.mantel.words.free}$). The groups are small, and most signed tablets are festival texts of
the late Empire, so these results describe one period and one part of the corpus.

\begin{table}[h]
  \centering\footnotesize
  \setlength{\tabcolsep}{2.5pt}
  \begin{tabular}{@{}>{\raggedright\arraybackslash}p{30mm} rr rrr@{}}
    \toprule
    Grouping & mss. & classes & spell. & words & categ. \\
    \midrule
    \input{generated/tab_groupings.tex} 
    \bottomrule
  \end{tabular}
  \caption{Clusters without labels against each grouping: adjusted mutual information (0 =
    chance). $\dagger$: not above shuffled labels ($p\geq0.05$).}
  \label{tab:groupings}
\end{table}

\begin{table}[h]
  \centering\footnotesize
  \setlength{\tabcolsep}{2.2pt}
  \begin{tabular}{@{}l rr rr rrr@{}}
    \toprule
    & mss. & classes & maj. & shuf. & spell. & words & both \\
    \midrule
    \input{generated/tab_scribes.tex} 
    \bottomrule
  \end{tabular}
  \caption{Signed manuscripts: leave-one-manuscript-out accuracy for scribe, family line and
    circle, with the majority baseline (maj.) and labels shuffled within each composition (shuf.,
    for the main model).}
  \label{tab:scribes}
\end{table}

\section{The tree of the traditions}
\label{sec:treeapp}
The tree of Figure~\ref{fig:tree} and its test follow the protocol of QTM. The features are those
of Section~\ref{sec:method} found in fewer than a quarter of the reference manuscripts. Support
comes from \Q{T.boot} bootstrap resamples of these features. To classify down the tree, each
branching compares the fragment with the normalised mean of all reference manuscripts below each
of its two branches; the full feature set is used here, as in QTM. A single tradition is only ever
assigned by QTM's own rule. The margin $\tau_b$ is the smallest at which the groups assigned to
held-out windows (10 folds, 3 to 40 words, the tree rebuilt in each fold) reach
\Q{E2.precision} precision. Short windows go to a group more often than long ones (three words:
\Q{T.val.k3.group} to a group, \Q{T.val.k3.tradition} to a tradition; forty words:
\Q{T.val.k40.group} and \Q{T.val.k40.tradition}).

\begin{figure*}[t]
  \centering
  \includegraphics[width=\linewidth]{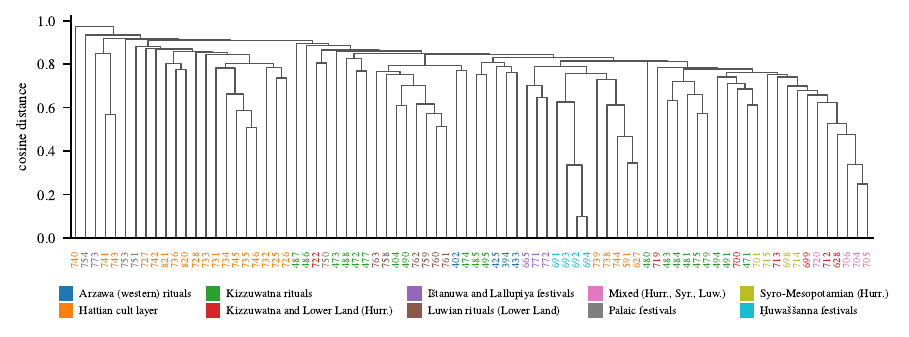}
  \caption{The tree of the compositions (CTH numbers with at least three reference manuscripts),
    coloured by tradition: average linkage on cosine distance over the distinctive features.}
  \label{fig:comptree}
\end{figure*}

The same clustering of the \Q{T.comp.n} compositions with at least three reference manuscripts
gives Figure~\ref{fig:comptree}. Compositions of one tradition often join compositions of another
before they join each other; only \Q{T.comp.onebranch} of \Q{T.comp.testable} traditions with at
least two such compositions form one branch of their own. Compositions differ in content more than
traditions do, so the tradition is the level at which shared vocabulary becomes visible, as the
held-out compositions of Section~\ref{sec:recovery} also show.

\section{Candidate parallels, duplicates and joins}
\label{sec:joins}
Once a tradition narrows the search, each fragment receives its five nearest compositions, as
candidate parallels, and its twenty nearest manuscripts among the \Q{KJ.pool} texts of the release, as
candidate duplicates or joins. A candidate is flagged when it shares at least half the fragment's
words, spells every shared word the same way, and shares a two-word phrase.
\Q{rel.orph.with_match_candidates} orphans have at least one flagged candidate. On the
\Q{KJ.duplicate.pairs} duplicate pairs of the Konkordanz, the partner is the nearest manuscript in
\Q{KJ.duplicate.top1.share} of cases and among the twenty nearest in
\Q{KJ.duplicate.top20.share}; the checks flag \Q{KJ.duplicate.top20pass} of these. Joins are beyond
what shared words can provide: two pieces of one tablet share context but rarely text, so the partner
ranks far lower (\Q{KJ.join.top20} of \Q{KJ.join.pairs} among the twenty nearest;
Appendix~\ref{sec:joinmodel}). The lists are leads, not findings, since a physical join needs
verification using the tablets themselves.

\section{A ranking model for joins}
\label{sec:joinmodel}
TLH\textsuperscript{dig} marks on every line of a joined text the piece it is preserved on. Splitting its joined
texts back into their pieces gives \Q{J1.query_pieces} query pieces from \Q{J1.joined_texts}
joins, each to be found among \Q{J1.units} units. A logistic regression re-ranks the nearest
candidates of each piece over twelve pair features of text, spelling, preserved sides and
columns, publication and excavation series, and size.
It is tested on compositions it was not fitted on (five folds grouped by CTH number). The gain is
real but modest (Table~\ref{tab:joins}): the partner reaches the top 20 for \Q{J1.model.r20} of
pieces, against \Q{J1.sim.r20} for similarity alone, and the median rank falls from
\Q{J1.sim.median} to \Q{J1.model.median}. On the Konkordanz's suspected joins the model ranks
\Q{J1.konk.join.model.hits20} of \Q{J1.konk.join.queries} in the top 20, against
\Q{J1.konk.join.sim.hits20} for similarity.

In its weights, word overlap (\Q{J1.w.wordoverlap}) and similarity
(\Q{J1.w.cosine}) favour a join, as do preserved columns that match (\Q{J1.w.columnoverlap}),
identical spellings (\Q{J1.w.samespelling}) and the same excavation series
(\Q{J1.w.sameseries}); the scribal rates have no measurable effect (\Q{J1.w.scribaldistance},
95\% interval \Q{J1.w.scribaldistance.ci}). Shared text is the strongest cue, so the model still
rewards what duplicates have in common. Find spot and
date, the evidence one would want, cannot be fitted honestly, because for known joins the
Konkordanz often derives them from the join itself. Text alone narrows the search
for a join but does not tell a join from a duplicate; that needs physical evidence.

\begin{table}[t]
  \centering
  \footnotesize
  \setlength{\tabcolsep}{3pt}
  \begin{tabular}{@{}l rrrr@{}}
    \toprule
    & top 1 & top 5 & top 20 & median rank \\
    \midrule
    \input{generated/tab_joins.tex} 
    \bottomrule
  \end{tabular}
  \caption{Finding the other piece of a known join: share of \Q{J1.query_pieces} pieces whose
    partner ranks in the top 1, 5 and 20, and its median rank, tested on compositions not used
    in fitting.}
  \label{tab:joins}
\end{table}

\end{document}

%% file: generated/numbers.tex
\qtmdef{A.E1.both.acc}{84\%}
\qtmdef{trad.count}{10}
\qtmdef{trad.countword}{ten}
\qtmdef{trad.Countword}{Ten}
\qtmdef{sense.rules}{39}
\qtmdef{B.folds}{10}
\qtmdef{B.windows.minwords}{40}
\qtmdef{B.centroid.balanced_acc}{80\%}
\qtmdef{B.logreg.balanced_acc}{76\%}
\qtmdef{B.svm.balanced_acc}{81\%}
\qtmdef{B.so.qtm_assigned}{515}
\qtmdef{B.so.svm_assigned}{862}
\qtmdef{B.so.both}{317}
\qtmdef{B.so.same_share}{92\%}
\qtmdef{B.so.svm_features_against_share}{44\%}
\qtmdef{B.so.svm_negative_weight_share}{55\%}
\qtmdef{B.so.qtm_features_against_share}{35\%}
\qtmdef{B.so.svm_against_to_for_mass}{72\%}
\qtmdef{B.so.qtm_against_to_for_mass}{40\%}
\qtmdef{B.so.top10shared}{5}
\qtmdef{B.svm.gain}{4}
\qtmdef{B.logreg.gain}{3}
\qtmdef{T.boot}{1{,}000}
\qtmdef{T.taub}{0.011}
\qtmdef{T.val.tradition}{53\%}
\qtmdef{T.val.group}{43\%}
\qtmdef{T.val.prec.group}{81\%}
\qtmdef{T.val.prec.pair}{84\%}
\qtmdef{T.val.k3.group}{52\%}
\qtmdef{T.val.k3.tradition}{39\%}
\qtmdef{T.val.k40.group}{30\%}
\qtmdef{T.val.k40.tradition}{69\%}
\qtmdef{T.orph.scored}{2{,}023}
\qtmdef{T.orph.tradition}{515}
\qtmdef{T.orph.group}{1{,}437}
\qtmdef{T.orph.group_upto5}{683}
\qtmdef{T.comp.n}{80}
\qtmdef{T.comp.onebranch}{1}
\qtmdef{T.comp.testable}{10}
\qtmdef{T.sup.hurrian3}{83\%}
\qtmdef{T.sup.kizzwest}{84\%}
\qtmdef{T.sup.core}{93\%}
\qtmdef{T.scr.scribes_2plus}{12}
\qtmdef{T.scr.scribes_several_traditions}{7}
\qtmdef{T.scr.scribes_across_main_split}{4}
\qtmdef{fig1.words}{20}
\qtmdef{fig1.assigned}{Luwian rituals (Puriyanni, Kuwattalla)}
\qtmdef{fig1.runnerup}{Kizzuwatna rituals}
\qtmdef{U.align}{76\%}
\qtmdef{UA.acc}{81\%}
\qtmdef{UA.placed}{446}
\qtmdef{UA.scored}{2{,}109}
\qtmdef{UA.both}{305}
\qtmdef{UA.translit.acc}{83\%}
\qtmdef{UA.translit.placed}{501}
\qtmdef{UA.kbo4452}{Syro-Mesopotamian (Hurrian)}
\qtmdef{UB.acc}{71\%}
\qtmdef{UB.placed}{695}
\qtmdef{UB.both}{273}
\qtmdef{UB.same}{242}
\qtmdef{orph.ebo_texts}{1{,}151}
\qtmdef{orph.orphans_total}{3{,}036}
\qtmdef{prev.fest.n}{884}
\qtmdef{prev.fest.of}{1{,}341}
\qtmdef{prev.rit.n}{13}
\qtmdef{prev.rit.of}{301}
\qtmdef{prev.orph.n}{3}
\qtmdef{rel.470.texts}{1{,}927}
\qtmdef{rel.500.texts}{481}
\qtmdef{rel.500.to_kizzuwatna_hurrian.share}{97\%}
\qtmdef{rel.residue.to_kizzuwatna_hurrian.share}{77\%}
\qtmdef{rel.670.texts}{3{,}560}
\qtmdef{rel.670.placed}{1{,}365}
\qtmdef{rel.670.top.n}{1{,}022}
\qtmdef{rel.832.texts}{4{,}272}
\qtmdef{rel.orph.with_match_candidates}{354}
\qtmdef{rel.all.texts}{11{,}440}
\qtmdef{rel.all.placed}{2{,}479}
\qtmdef{corpus.orphans_used}{2{,}023}
\qtmdef{corpus.orphan_median}{7}
\qtmdef{E1.both.acc}{83\%}
\qtmdef{E1.both.majority}{27\%}
\qtmdef{E1.both.null_mean}{16\%}
\qtmdef{E1.both.n}{1{,}643}
\qtmdef{trad.minrecall}{67\%}
\qtmdef{trad.maxrecall}{94\%}
\qtmdef{trad.smallest.n}{30}
\qtmdef{E2.both.k3}{45\%}
\qtmdef{E2.both.k10}{61\%}
\qtmdef{E2.margin}{0.024}
\qtmdef{E2.precision}{80\%}
\qtmdef{chance}{10\%}
\qtmdef{E3.both.acc}{53\%}
\qtmdef{E3.both.majority}{22\%}
\qtmdef{E5.assigned}{515}
\qtmdef{E5.top}{Kizzuwatna rituals}
\qtmdef{E5.top.share}{46\%}
\qtmdef{E7.logograms.acc}{69\%}
\qtmdef{E7.lexicon.acc}{67\%}
\qtmdef{E7.foreign.acc}{80\%}
\qtmdef{E7.collapsed.acc}{54\%}
\qtmdef{E7.spelling.acc}{50\%}
\qtmdef{E9.genres.placed.lo}{13\%}
\qtmdef{E9.genres.placed.hi}{17\%}
\qtmdef{E9.genres.count}{six}
\qtmdef{E9.orph.outside}{128}
\qtmdef{E10a.compositions}{94}
\qtmdef{E10a.compositions_correct}{71}
\qtmdef{E10b.cths}{391, 429, 463}
\qtmdef{E10b.claim.p}{<0.01}
\qtmdef{E11a.decision.agentsanddeities}{42\%}
\qtmdef{E11b.common.ref}{11\%}
\qtmdef{E11b.common.similarity}{47\%}
\qtmdef{D.dated.share}{89\%}
\qtmdef{D.OS}{40}
\qtmdef{D.MS}{322}
\qtmdef{D.NS}{1{,}103}
\qtmdef{D.unknown}{179}
\qtmdef{D.cramer}{0.25}
\qtmdef{D.acc}{83\%}
\qtmdef{D.null.within}{17\%}
\qtmdef{D.NStoold.acc}{85\%}
\qtmdef{D.NStoold.luwianfestivalsistanuwalallupiya}{9/16}
\qtmdef{D.NStoold.palaicfestivals}{0/8}
\qtmdef{D.eta.periodwithinmax}{2.5\%}
\qtmdef{D.eta.traditionwins}{7}
\qtmdef{D.eta.n}{7}
\qtmdef{D.g.bacc}{69\%}
\qtmdef{D.g.null}{58\%}
\qtmdef{G.konk.samesection}{99\%}
\qtmdef{G.traditions.signs}{0.42}
\qtmdef{G.genrereference.signs}{0.24}
\qtmdef{G.genre.signs}{0.37}
\qtmdef{G.composition.signs}{0.32}
\qtmdef{G.scriptdate.signs}{0.03}
\qtmdef{G.scribe.signs}{0.22}
\qtmdef{S.signedintlhdig}{190}
\qtmdef{S.bookkonkordanzsamescribe}{81}
\qtmdef{S.bookkonkordanzcompared}{83}
\qtmdef{S.scribes2plus}{26}
\qtmdef{S.mssofscribes2plus}{83}
\qtmdef{S.scribe.both.acc}{30\%}
\qtmdef{S.scribe.both.nullwithincomposition}{23\%}
\qtmdef{S.scribe.layer.spelling}{19\%}
\qtmdef{S.scribe.layer.collapsed}{20\%}
\qtmdef{S.mantel.signs.free}{0.16}
\qtmdef{S.mantel.signs.free.p}{<0.01}
\qtmdef{S.mantel.signs.withingenre.p}{<0.01}
\qtmdef{S.mantel.signs.nosamecomposition.p}{=0.05}
\qtmdef{S.mantel.words.free}{0.17}
\qtmdef{R1.A.n}{1{,}642}
\qtmdef{R1.A.acc}{83\%}
\qtmdef{R1.A.arzawawesternrituals.n}{32}
\qtmdef{R1.A.arzawawesternrituals.acc}{81\%}
\qtmdef{R1.A.luwianritualspuriyannikuwattalla.n}{58}
\qtmdef{R1.A.luwianritualspuriyannikuwattalla.acc}{83\%}
\qtmdef{R1.B.n}{1{,}903}
\qtmdef{R1.B.acc}{82\%}
\qtmdef{R1.B.arzawawesternrituals.n}{38}
\qtmdef{R1.B.arzawawesternrituals.acc}{71\%}
\qtmdef{R1.B.luwianritualspuriyannikuwattalla.n}{107}
\qtmdef{R1.B.luwianritualspuriyannikuwattalla.acc}{86\%}
\qtmdef{J1.units}{20{,}900}
\qtmdef{J1.query_pieces}{2{,}653}
\qtmdef{J1.joined_texts}{1{,}021}
\qtmdef{J1.sim.r20}{43\%}
\qtmdef{J1.sim.median}{36}
\qtmdef{J1.konk.join.sim.hits20}{3}
\qtmdef{J1.konk.join.queries}{10}
\qtmdef{J1.model.r20}{47\%}
\qtmdef{J1.model.median}{9}
\qtmdef{J1.konk.join.model.hits20}{5}
\qtmdef{J1.konk.join.queries}{10}
\qtmdef{J1.w.cosine}{+0.51}
\qtmdef{J1.w.wordoverlap}{+0.30}
\qtmdef{J1.w.samespelling}{+0.12}
\qtmdef{J1.w.scribaldistance}{−0.04}
\qtmdef{J1.w.scribaldistance.ci}{−0.13 to 0.05}
\qtmdef{J1.w.columnoverlap}{+0.21}
\qtmdef{J1.w.sameseries}{+0.09}
\qtmdef{KJ.duplicate.pairs}{332}
\qtmdef{KJ.join.pairs}{19}
\qtmdef{KJ.join.top20}{7}
\qtmdef{KJ.pool}{19{,}416}
\qtmdef{KJ.duplicate.top20pass}{48}
\qtmdef{KJ.duplicate.top20.share}{67\%}
\qtmdef{KJ.duplicate.top1.share}{31\%}
\qtmdef{KJ.join.top20.share}{37\%}
\qtmdef{wc.audit.n}{178}
\qtmdef{wc.audit.after.corpus}{92\%}
\qtmdef{AC.onlyA}{396}
\qtmdef{AC.onlyA.luwian}{14}
\qtmdef{AC.onlyA.luwian.sugi}{13}
\qtmdef{tlh.texts}{23{,}721}
\qtmdef{tlh.words}{1.3}

%% file: generated/case_data_c.tex
\expandafter\def\csname case@txtid\endcsname{KBo 44.52}
\expandafter\def\csname case@filed\endcsname{470}
\expandafter\def\csname case@words\endcsname{50}
\expandafter\def\csname case@top\endcsname{Syro-Mesopotamian (Hurrian)}
\expandafter\def\csname case@topshort\endcsname{Syro-Mesopotamian}
\expandafter\def\csname case@second\endcsname{Kizzuwatna rituals}
\expandafter\def\csname case@secondshort\endcsname{Kizzuwatna rituals}
\expandafter\def\csname case@s1\endcsname{0.42}
\expandafter\def\csname case@s2\endcsname{0.31}
\expandafter\def\csname case@margin\endcsname{0.11}
\expandafter\def\csname case@tau\endcsname{0.024}
\expandafter\def\csname case@nfeat\endcsname{162}
\expandafter\def\csname case@dim\endcsname{24{,}070}
\expandafter\def\csname case@ntop\endcsname{149}
\expandafter\def\csname case@nsecond\endcsname{211}
\expandafter\def\csname case@common\endcsname{28\%}
\expandafter\def\csname case@idf.rare\endcsname{0.0}
\expandafter\def\csname case@idf.common\endcsname{1.2}
\expandafter\def\csname case@nn1\endcsname{KBo 59.165}
\expandafter\def\csname case@nn1cth\endcsname{701}
\expandafter\def\csname case@nn.409\endcsname{0}
\expandafter\def\csname case@nn.modecth\endcsname{701}
\expandafter\def\csname case@nn.mode\endcsname{3}

\expandafter\def\csname case@gen.word\endcsname{tai}
\expandafter\def\csname case@gen.x.w\endcsname{0.10}
\expandafter\def\csname case@gen.idf.word\endcsname{2.0}

\expandafter\def\csname case@gen.idf.common\endcsname{1.1}

%% file: figures/map_fragment_fig_cshum.tex
%% Figure 1: where the archives are (map) and what an orphan looks like (KBo 24.8, CTH 470).
%% Map: figures/make_archive_map.py (base map fetched, not in git). Fragment images:
%% figures/fetch_fragment_images.sh (not in git). Transliteration: TLHdig 0.4, KBo 24.8.
\providecolor{clay}{RGB}{176,74,46}
\newcommand{\hb}[1]{{\notodisplay #1}}   % half brackets, missing in Termes
\newcommand{\hit}[1]{\textit{#1}}                         % Hittite and Akkadograms in italics
\begin{figure*}[!t]
  \centering
  \input{figures/map_fragment_body.tex}
  \caption{Hittite archives and one of their orphans. (a) Hittite archives in Anatolia
    \citep[after][]{cammarosano2017map}, marked with squares showing the number of tablets and fragments
    \citep{hoffner2024grammar,rieken2019kayalipinar}. (b) Photograph, (c) hand copy and (d)
    TLH\textsuperscript{dig} transliteration of the orphan fragment KBo 24.8 (\CTH{470}). Circles
    mark lost signs, estimated from the line layout in TLH\textsuperscript{dig}. QTM assigns it
    to the \Q{fig1.assigned}, with the \Q{fig1.runnerup} second.}
  \label{fig:fragment}
\end{figure*}

%% file: figures/map_fragment_body.tex
%% Body of Figure 1 (map, photo, hand copy, transliteration); used by map_fragment_fig.tex and,
%% for the Word copy, by fig1_standalone.tex.
  \begin{minipage}[b]{0.46\linewidth}\centering
    \resizebox{\linewidth}{!}{\input{generated/archive_map_G.tex}}\\[2pt]
    {\footnotesize (a)}
  \end{minipage}\hfill
  \begin{minipage}[b]{0.27\linewidth}\centering
    \includegraphics[height=5.1cm]{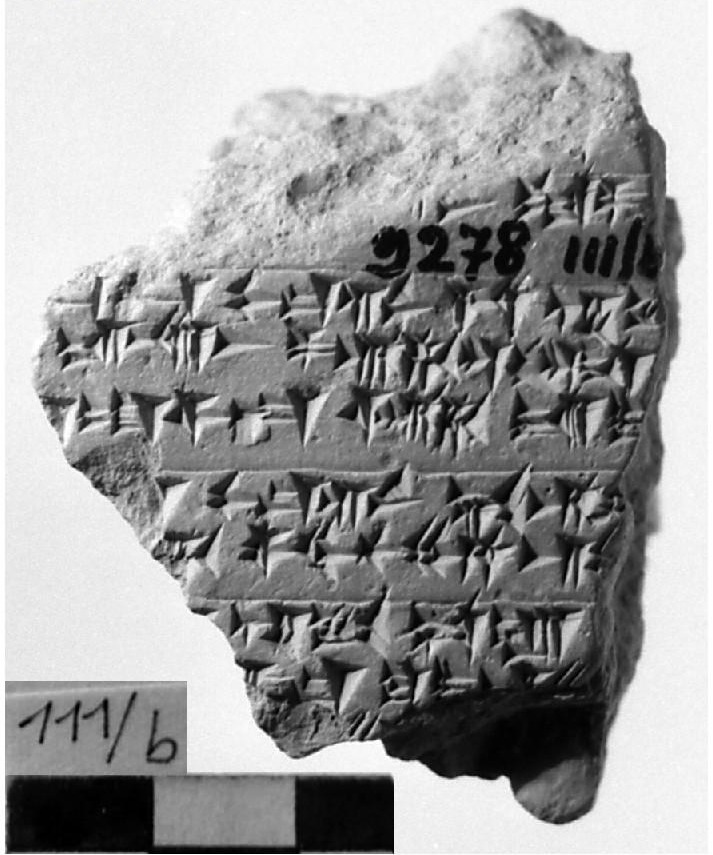}\\[2pt]
    {\footnotesize (b)}
  \end{minipage}\hfill
  \begin{minipage}[b]{0.26\linewidth}\centering
    \includegraphics[height=5.1cm]{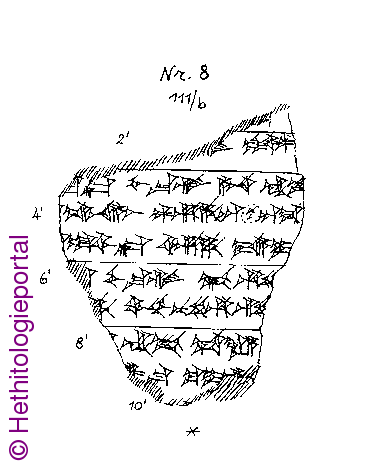}\\[2pt]
    {\footnotesize (c)}
  \end{minipage}\\[6pt]
  \begin{minipage}{\linewidth}\centering\small
    \begin{tabular}{@{}r@{\hspace{6pt}}l@{}}\input{generated/kbo24_8_translit_a.tex}\end{tabular}\hspace{2em}%
    \begin{tabular}{@{}r@{\hspace{6pt}}l@{}}\input{generated/kbo24_8_translit_b.tex}\end{tabular}\\[3pt]
    {\footnotesize (d)}
  \end{minipage}

%% file: generated/archive_map_G.tex
% generated by figures/make_archive_map.py; do not edit
\begin{tikzpicture}
\node[anchor=south west, inner sep=0] at (0,0) {\includegraphics[width=7.7cm]{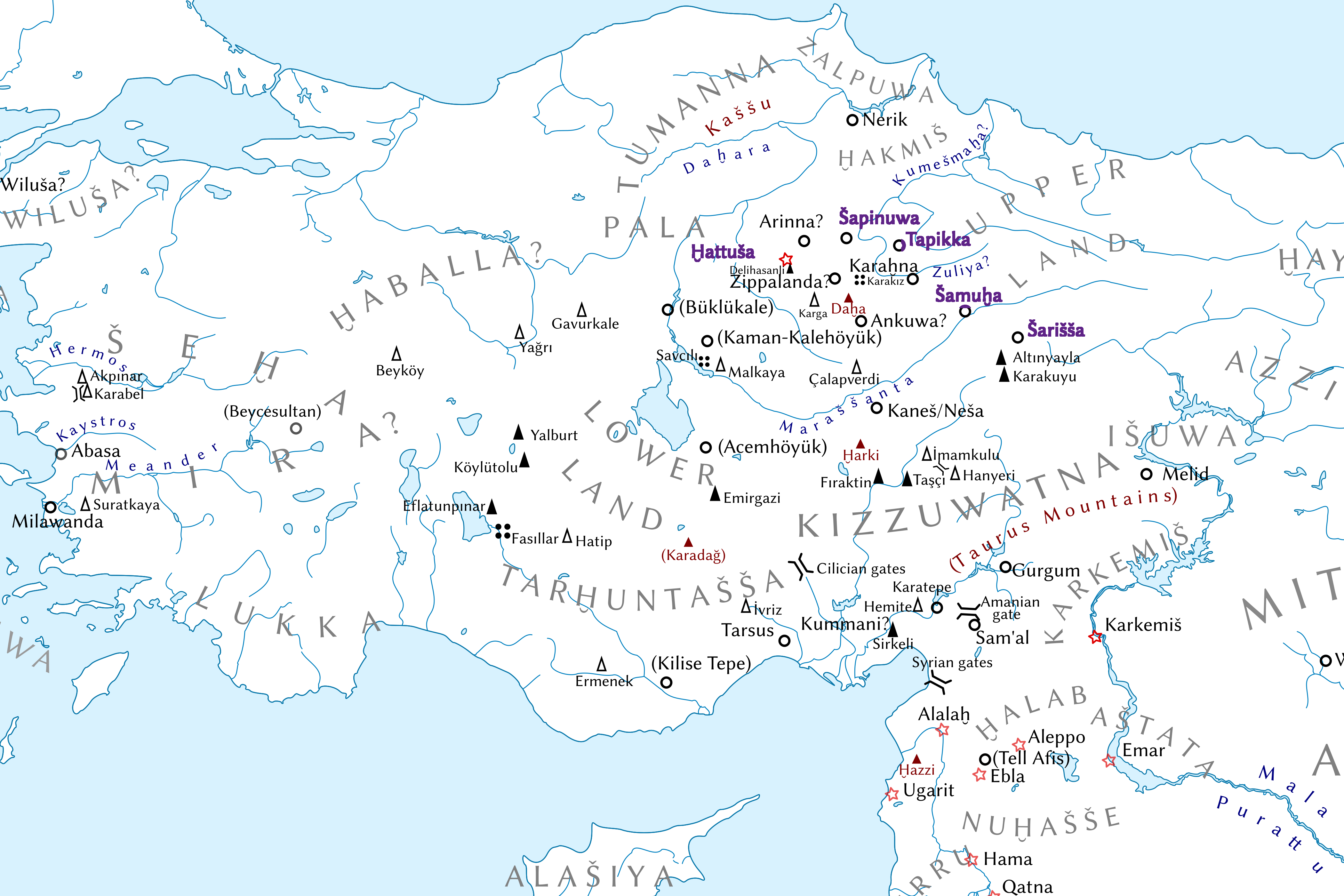}};
\draw[gray!60, line width=0.3pt] (0,0) rectangle (7.7,5.133);
\filldraw[fill=clay, draw=white, line width=0.35pt] (4.421,3.562) rectangle (4.591,3.732);
\filldraw[fill=clay, draw=white, line width=0.35pt] (4.784,3.708) rectangle (4.914,3.838);
\filldraw[fill=clay, draw=white, line width=0.35pt] (5.102,3.679) rectangle (5.202,3.779);
\filldraw[fill=clay, draw=white, line width=0.35pt] (5.481,3.301) rectangle (5.581,3.401);
\filldraw[fill=clay, draw=white, line width=0.35pt] (5.793,3.167) rectangle (5.867,3.242);
\filldraw[fill=white, draw=gray!50, line width=0.2pt, rounded corners=1pt] (0.1,0.1) rectangle (1.7200000000000002,1.120);
\node[anchor=north west, font=\fontsize{4}{4.8}\selectfont\bfseries, inner sep=1pt] at (0.14,1.100) {Tablets and fragments};
\filldraw[fill=clay, draw=white, line width=0.35pt] (0.165,0.735) rectangle (0.335,0.905);
\node[anchor=west, font=\fontsize{4}{4.8}\selectfont, inner sep=1pt] at (0.4,0.820) {over 10{,}000};
\filldraw[fill=clay, draw=white, line width=0.35pt] (0.185,0.555) rectangle (0.315,0.685);
\node[anchor=west, font=\fontsize{4}{4.8}\selectfont, inner sep=1pt] at (0.4,0.620) {1{,}000--10{,}000};
\filldraw[fill=clay, draw=white, line width=0.35pt] (0.200,0.370) rectangle (0.300,0.470);
\node[anchor=west, font=\fontsize{4}{4.8}\selectfont, inner sep=1pt] at (0.4,0.420) {100--1{,}000};
\filldraw[fill=clay, draw=white, line width=0.35pt] (0.212,0.183) rectangle (0.287,0.258);
\node[anchor=west, font=\fontsize{4}{4.8}\selectfont, inner sep=1pt] at (0.4,0.220) {under 100};
\node[anchor=south east, font=\fontsize{4}{4.8}\selectfont, text=gray!70!black, fill=white, inner sep=1.5pt] at (7.7,0) {Base map: Cammarosano, CC BY-SA};
\end{tikzpicture}

%% file: generated/kbo24_8_translit_a.tex
% generated by figures/make_fragment_translit.py; do not edit
1$'$ & [\ensuremath{\circ}\,\ensuremath{\circ}\,\ensuremath{\circ}\,\ensuremath{\circ}\,\ensuremath{\circ}\,\ensuremath{\circ}\,\ensuremath{\circ}\,\ensuremath{\circ}\,\ensuremath{\circ}\,\ensuremath{\circ}\,\ensuremath{\circ}]x[\ensuremath{\circ}] \\
2$'$ & [\ensuremath{\circ}\,\ensuremath{\circ}\,\ensuremath{\circ}\,\ensuremath{\circ}\,\ensuremath{\circ}\,\{MUNUS\}ŠU.G]I EGIR-\hit{pa} [\ensuremath{\circ}\,\ensuremath{\circ}] \\
3$'$ & [\ensuremath{\circ}]x-\hit{kán} \{MUNUS\}ŠU.GI \hit{A-NA} EN SIS[KUR \ensuremath{\circ}\,\ensuremath{\circ}\,\ensuremath{\circ}] \\
4$'$ & [\ensuremath{\circ}]x \hit{iš-na-a-aš pa-tal-ḫa-an} (erasure) \hit{an-da} [\ensuremath{\circ}] \\
5$'$ & [\ensuremath{\circ}]x-\hit{at-ši-kán ar-ḫa da-a-i} [\ensuremath{\circ}\,\ensuremath{\circ}] \\

%% file: generated/kbo24_8_translit_b.tex
% generated by figures/make_fragment_translit.py; do not edit
6$'$ & [\ensuremath{\circ}]x \{MUNUS\}ŠU.GI \{DUG\}\hit{ḫu-p}[\hit{u-} \ensuremath{\circ}\,\ensuremath{\circ}\,\ensuremath{\circ}\,\ensuremath{\circ}] \\
7$'$ & [\hit{ar-ḫ}]\hit{a wa-aḫ-nu-uz-zi} [\ensuremath{\circ}\,\ensuremath{\circ}\,\ensuremath{\circ}\,\ensuremath{\circ}\,\ensuremath{\circ}] \\
8$'$ & [\ensuremath{\circ}\,\ensuremath{\circ}]x EN SISKUR \hit{ša-ra-a} [\ensuremath{\circ}\,\ensuremath{\circ}\,\ensuremath{\circ}] \\
9$'$ & [\ensuremath{\circ}\,\ensuremath{\circ}\,U]DU-\hit{ŠU ku-i-}\hb{⸢}\hit{e}\hb{⸣}\hit{-e}[\hit{š} \ensuremath{\circ}\,\ensuremath{\circ}\,\ensuremath{\circ}\,\ensuremath{\circ}] \\
10$'$ & [\ensuremath{\circ}\,\ensuremath{\circ}\,\ensuremath{\circ}\,\ensuremath{\circ}\,\ensuremath{\circ}]x x[\ensuremath{\circ}\,\ensuremath{\circ}\,\ensuremath{\circ}\,\ensuremath{\circ}\,\ensuremath{\circ}] \\

%% file: generated/tab_traditions_wide.tex
% generated by make_numbers.py; do not edit
Kizzuwatna and Lower Land (Hurr.) & 628, 699--700, 711--713, 719, 722 & \textbf{\citealt{wegner1991chs}} & \citealt{kummel1967ersatzrituale} \textrightarrow{} \citealt{reyhan2025aran} & 303 \\
Syro-Mesopotamian (Hurr.) & 698, 701, 714--715, 721 & \textbf{\citealt{salvini1986chs}} & \citealt{rost1953familienzwist} \textrightarrow{} \citealt{roth2021bsiel} & 149 \\
Mixed (Hurr., Syr., Luw.) & 704--706, 720 & \textbf{\citealt{wegner2002chs}} & \citealt{carruba1966wisurijanza} \textrightarrow{} \citealt{groddek2025fsvandenhout} & 193 \\
Ištanuwa and Lallupiya festivals & 665, 771--773 & \textbf{\citealt{starke1985kluw}} & \citealt{jakobrost1972malli} \textrightarrow{} \citealt{sasseville2020bsiel} & 48 \\
Ḫuwaššanna festivals & 690--694 & \textbf{\citealt{yoshida1996sonnengottheiten}} & \citealt{goetze1964jcs} \textrightarrow{} \citealt{roth2021bsiel} & 182 \\
Palaic festivals & 750--754 & \textbf{\citealt{steitler2017solar}} & \citealt{carruba1970palaische} \textrightarrow{} \citealt{sasseville2021kz} & 30 \\
Kizzuwatna rituals & 404, 471--499 & \textbf{\citealt{miller2004studies}} & \citealt{ehelolf1932mdog} \textrightarrow{} \citealt{torri2022hausamhang} & 211 \\
Arzawa (western) rituals & 394, 402, 406, 410, 425, 433 & \textbf{\citealt{mouton2010jcs}} & \citealt{meriggi1960rha} \textrightarrow{} \citealt{roth2021bsiel} & 32 \\
Luwian rituals (Lower Land) & 758--763 & \textbf{\citealt{yakubovich2023luwili}} & \citealt{otten1969ritual} \textrightarrow{} \citealt{starke1985kluw} & 58 \\
Hattian cult layer & 591, 627, 725--729, 731--746, 820--821 & \textbf{\citealt{klinger1996hattische}} & \citealt{vieyra1965ra} \textrightarrow{} \citealt{groddek2026fstaracha} & 437 \\

%% file: generated/tab_summary.tex
% generated by make_numbers.py; do not edit
Kizzuwatna and Lower Land (Hurr.) & 303 & 76\% & 3/8 & 50 & realia 34\% \\
Syro-Mesopotamian (Hurr.) & 149 & 68\% & 1/5 & 54 & realia 32\% \\
Mixed (Hurr., Syr., Luw.) & 193 & 67\% & 3/4 & 21 & agents, deities 44\% \\
Ištanuwa and Lallupiya festivals & 48 & 77\% & 2/4 & 3 & agents, deities 50\% \\
Ḫuwaššanna festivals & 182 & 92\% & 5/5 & 12 & agents, deities 75\% \\
Palaic festivals & 30 & 73\% & 0/5 & 0 & agents, deities 66\% \\
Kizzuwatna rituals & 211 & 89\% & 24/26 & 238 & realia 29\% \\
Arzawa (western) rituals & 32 & 88\% & 2/6 & 14 & realia 33\% \\
Luwian rituals (Lower Land) & 58 & 79\% & 6/6 & 42 & foreign words 69\% \\
Hattian cult layer & 437 & 94\% & 25/25 & 81 & agents, deities 46\% \\

%% file: generated/tab_baselines_lin.tex
% generated by make_numbers.py; do not edit
Nearest centroid (QTM) & 83\% & 80\% & 55\% & 64\% & 70\% & 49\% \\
Logistic regression & 86\% & 76\% & 54\% & 65\% & 73\% & 59\% \\
Linear SVM & 87\% & 81\% & 56\% & 67\% & 74\% & 64\% \\

%% file: generated/tree_fig.tex
% generated by make_numbers.py from E16_tree.json; do not edit
\begin{tikzpicture}[treeline/.style={line width=0.7pt, color=black!80},
  support/.style={font=\scriptsize, color=black!55, inner sep=1.5pt},
  orphbox/.style={font=\scriptsize\bfseries, color=white, fill=orphcol, rounded corners=1.5pt,
    inner sep=1.2pt, outer sep=1.2pt},
  leafname/.style={font=\footnotesize, anchor=west, inner sep=1pt},
  leafnum/.style={font=\footnotesize\bfseries, color=orphcol, anchor=east, inner sep=1pt}]
\definecolor{orphcol}{RGB}{176,74,46}
\draw[treeline] (2.571,-1.290) -- (2.571,-1.720);
\draw[treeline] (2.571,-1.290) -- (3.000,-1.290);
\draw[treeline] (2.571,-1.720) -- (3.000,-1.720);
\draw[treeline] (2.571,-2.150) -- (2.571,-2.580);
\draw[treeline] (2.571,-2.150) -- (3.000,-2.150);
\draw[treeline] (2.571,-2.580) -- (3.000,-2.580);
\draw[treeline] (2.571,-3.440) -- (2.571,-3.870);
\draw[treeline] (2.571,-3.440) -- (3.000,-3.440);
\draw[treeline] (2.571,-3.870) -- (3.000,-3.870);
\draw[treeline] (2.143,-3.010) -- (2.143,-3.655);
\draw[treeline] (2.143,-3.010) -- (3.000,-3.010);
\draw[treeline] (2.143,-3.655) -- (2.571,-3.655);
\node[support, anchor=south east] at (2.571,-3.655) {99};
\node[orphbox, anchor=north east] at (2.541,-3.655) {70};
\draw[treeline] (1.714,-2.365) -- (1.714,-3.333);
\draw[treeline] (1.714,-2.365) -- (2.571,-2.365);
\draw[treeline] (1.714,-3.333) -- (2.143,-3.333);
\node[support, anchor=north east] at (2.571,-2.365) {84};
\node[orphbox, anchor=south east] at (2.541,-2.365) {186};
\node[support, anchor=south east] at (2.143,-3.333) {83};
\node[orphbox, anchor=north east] at (2.113,-3.333) {45};
\draw[treeline] (1.286,-1.505) -- (1.286,-2.849);
\draw[treeline] (1.286,-1.505) -- (2.571,-1.505);
\draw[treeline] (1.286,-2.849) -- (1.714,-2.849);
\node[support, anchor=north east] at (2.571,-1.505) {55};
\node[orphbox, anchor=south east] at (2.541,-1.505) {182};
\node[support, anchor=south east] at (1.714,-2.849) {36};
\node[orphbox, anchor=north east] at (1.684,-2.849) {200};
\draw[treeline] (0.857,-0.860) -- (0.857,-2.177);
\draw[treeline] (0.857,-0.860) -- (3.000,-0.860);
\draw[treeline] (0.857,-2.177) -- (1.286,-2.177);
\node[support, anchor=south east] at (1.286,-2.177) {93};
\node[orphbox, anchor=north east] at (1.256,-2.177) {492};
\draw[treeline] (0.429,-0.430) -- (0.429,-1.518);
\draw[treeline] (0.429,-0.430) -- (3.000,-0.430);
\draw[treeline] (0.429,-1.518) -- (0.857,-1.518);
\node[support, anchor=south east] at (0.857,-1.518) {60};
\node[orphbox, anchor=north east] at (0.827,-1.518) {109};
\draw[treeline] (0.000,-0.000) -- (0.000,-0.974);
\draw[treeline] (0.000,-0.000) -- (3.000,-0.000);
\draw[treeline] (0.000,-0.974) -- (0.429,-0.974);
\node[support, anchor=south east] at (0.429,-0.974) {44};
\node[orphbox, anchor=north east] at (0.399,-0.974) {153};
\node[leafname] at (3.080,-0.000) {Palaic festivals};
\node[leafnum] at (7.550,-0.000) {0};
\node[leafname] at (3.080,-0.430) {Luwian rituals (Lower Land)};
\node[leafnum] at (7.550,-0.430) {42};
\node[leafname] at (3.080,-0.860) {Ḫuwaššanna festivals};
\node[leafnum] at (7.550,-0.860) {12};
\node[leafname] at (3.080,-1.290) {Hattian cult layer};
\node[leafnum] at (7.550,-1.290) {81};
\node[leafname] at (3.080,-1.720) {Ištanuwa and Lallupiya festivals};
\node[leafnum] at (7.550,-1.720) {3};
\node[leafname] at (3.080,-2.150) {Arzawa (western) rituals};
\node[leafnum] at (7.550,-2.150) {14};
\node[leafname] at (3.080,-2.580) {Kizzuwatna rituals};
\node[leafnum] at (7.550,-2.580) {238};
\node[leafname] at (3.080,-3.010) {Syro-Mesopotamian (Hurr.)};
\node[leafnum] at (7.550,-3.010) {54};
\node[leafname] at (3.080,-3.440) {Kizz. and Lower Land (Hurr.)};
\node[leafnum] at (7.550,-3.440) {50};
\node[leafname] at (3.080,-3.870) {Mixed (Hurr., Syr., Luw.)};
\node[leafnum] at (7.550,-3.870) {21};
\node[leafnum, font=\scriptsize\itshape] at (7.550,0.408) {orphans};
\end{tikzpicture}

%% file: generated/tab_bins.tex
% generated by make_numbers.py; do not edit
\CTH{470} rituals & 1{,}927 & 424 & 80\% & 8\% & 12\% \\
\CTH{500} Kizzuwatna rituals & 481 & 182 & 97\% & 2\% & 2\% \\
\CTH{390}--469 unclaimed rituals & 1{,}043 & 267 & 77\% & 10\% & 13\% \\
\CTH{670} festivals & 3{,}560 & 1{,}365 & 20\% & 78\% & 1\% \\
\CTH{832} various content & 4{,}272 & 226 & 53\% & 40\% & 7\% \\

%% file: generated/tab_layers.tex
% generated by make_numbers.py; do not edit
Logograms (Sumero- and Akkadograms) & 1{,}585 & 24\% & 12\% & \textbf{69\%} \\
Hittite vocabulary & 1{,}578 & 24\% & 14\% & \textbf{67\%} \\
Foreign-language words (Hurrian, Luwian, Hattian, Palaic) & 685 & 31\% & 15\% & \textbf{80\%} \\
Variable words, spelling collapsed & 1{,}540 & 25\% & 10\% & \textbf{54\%} \\
Variable words, spelling kept & 1{,}487 & 25\% & 11\% & \textbf{50\%} \\
Seven orthographic rates (LDA, 10-fold) & 1{,}644 & 27\% & 26\% & \textbf{38\%} \\

%% file: generated/tab_dating.tex
% generated by make_numbers.py; do not edit
All reference manuscripts & 1{,}644 & 83\% \\
\quad null: labels shuffled within period & & 17\% \\
Date alone (best tradition per period) & 1{,}465 & 27\% \\
New Script only (reference and test) & 1{,}103 & 81\% \\
Old and Middle Script only & 362 & 86\% \\
New Script centroids, older manuscripts & 362 & 85\% \\
Older centroids, New Script manuscripts & 1{,}103 & 74\% \\
Orthographic rates (LDA), all & 1{,}644 & 38\% \\
Orthographic rates (LDA), New Script only & 1{,}103 & 39\% \\
Middle vs.\ New Script within traditions (bal.) & 1{,}425 & 69\% \\

%% file: generated/tab_groupings.tex
% generated by make_numbers.py; do not edit
Ritual and festival traditions & 1{,}642 & 10 & 0.42 & 0.41 & 0.20 \\
\quad genre, same manuscripts & 1{,}642 & 4 & 0.24 & 0.19 & 0.10 \\
Genre (CTH section), whole corpus & 9{,}855 & 13 & 0.37 & 0.35 & 0.30 \\
\quad CTH subsection & 9{,}855 & 40 & 0.37 & 0.35 & 0.28 \\
\quad section of the Konkordanz CTH & 9{,}255 & 13 & 0.37 & 0.35 & 0.30 \\
Composition (CTH number) & 7{,}761 & 508 & 0.32 & 0.32 & 0.19 \\
Script date & 8{,}447 & 3 & 0.03 & 0.01 & 0.01 \\
Scribe & 83 & 26 & 0.22 & 0.24 & 0.12 \\
\quad family line & 94 & 13 & 0.18 & 0.18 & 0.11 \\
\quad scribal circle & 94 & 6 & 0.20 & 0.18 & 0.06 \\

%% file: generated/tab_scribes.tex
% generated by make_numbers.py; do not edit
Scribe & 83 & 26 & 11\% & 23\% & 30\% & 30\% & 30\% \\
Family line & 94 & 13 & 22\% & 39\% & 39\% & 42\% & 42\% \\
Scribal circle & 94 & 6 & 57\% & 78\% & 79\% & 79\% & 80\% \\

%% file: generated/tab_joins.tex
% generated by make_numbers.py; do not edit
Similarity ranking & 11\% & 27\% & 43\% & 36 \\
Join model (re-ranking) & 13\% & 31\% & 47\% & 9 \\